\PassOptionsToPackage{numbers, compress}{natbib}
\documentclass{article}

\usepackage[preprint]{neurips_2026}
\usepackage[utf8]{inputenc}
\usepackage[T1]{fontenc}
\usepackage{hyperref}
\usepackage{url}
\usepackage{booktabs}
\usepackage{amsfonts}
\usepackage{amsmath}
\usepackage{amssymb}
\usepackage{mathtools}
\usepackage{microtype}
\usepackage{xcolor}
\usepackage{graphicx}
\definecolor{dpcblue}{HTML}{234E70}
\definecolor{dpcgreen}{HTML}{2F6F4E}
\definecolor{dpcgold}{HTML}{8A6F2A}
\definecolor{dpcgray}{HTML}{4B5563}
\definecolor{dpclightblue}{HTML}{EAF2F8}
\definecolor{dpclightgreen}{HTML}{EDF7F1}
\definecolor{dpclightgold}{HTML}{F8F2DD}
\definecolor{dpclightgray}{HTML}{F3F4F6}

\newcommand{\dpctakeaway}[1]{%
  \begin{center}
  \fcolorbox{dpcblue}{dpclightblue}{%
    \begin{minipage}{0.94\linewidth}
    \small\textbf{Claim boundary.} #1
    \end{minipage}}
  \end{center}
}

\newcommand{\dpcboxbluew}[3]{%
  \fcolorbox{dpcblue}{dpclightblue}{%
    \begin{minipage}[c][#2][c]{#3}
    \centering\scriptsize #1
    \end{minipage}}%
}

\newcommand{\dpcboxgreenw}[3]{%
  \fcolorbox{dpcgreen}{dpclightgreen}{%
    \begin{minipage}[c][#2][c]{#3}
    \centering\scriptsize #1
    \end{minipage}}%
}

\newcommand{\dpcboxgoldw}[3]{%
  \fcolorbox{dpcgold}{dpclightgold}{%
    \begin{minipage}[c][#2][c]{#3}
    \centering\scriptsize #1
    \end{minipage}}%
}

\newcommand{\dpcboxgrayw}[3]{%
  \fcolorbox{dpcgray}{dpclightgray}{%
    \begin{minipage}[c][#2][c]{#3}
    \centering\scriptsize #1
    \end{minipage}}%
}

\title{Decision-Process Cards: Rethinking How RL Claims Are Reported}

\author{%
  Anvi Kohli \\
  AI Institute, University of South Carolina \\
  anvikohli.work@gmail.com
  \And
  Vedant Khandelwal \\
  AI Institute, University of South Carolina \\
  vedant@email.sc.edu
  \And
  Rishit Agrawal \\
  AI Institute, University of South Carolina \\
  rishitag@iitbhilai.ac.in
  \And
  Rahul Maity \\
  AI Institute, University of South Carolina \\
  rahulmaity9977@gmail.com
  \And
  Amit Sheth \\
  AI Institute, University of South Carolina,\\
  Indian AI Research Organization (IAIRO), India \\
  amit@sc.edu
}

\begin{document}

\maketitle

\begin{abstract}
Reinforcement learning (RL) is widely used in large language model (LLM) post-training, reasoning, and agent research. Yet reward gains alone do not identify the decision process being improved. The same terms can refer to fixed-data preference fitting, learned-reward optimization, verifiable-reward RL, inference-time search, tool-mediated control, or deployed policy adaptation, each supporting different scientific conclusions. We argue that papers applying RL to LLMs should include \emph{Decision-Process Cards (DPC)}, a tiered report attached to each claim. It records the state or belief, action granularity, reward and cost source, support assumptions, value or uncertainty object, model interface, and adaptation surface. The DPC is a claim-ceiling device, not a requirement that every paper address every RL challenge. Completion-only preference papers require different evidence than RLVR systems, tool-using agents, or deployed adaptive agents. Our qualitative review of representative work identifies technical progress across multiple settings, but finds limited standardization of their boundaries, assumptions, and evidence requirements. Explicit DPC fields would help reviewers and readers assess what was optimized, the supporting data, reward or verifier validity, constraints, and adaptation surface.

\begin{center}
    \small
    \textbf{Project Website:}
    \href{https://decision-process-cards.github.io/dpc-neurips-2026/}
    {decision-process-cards.github.io/dpc-neurips-2026}
\end{center}

\end{abstract}

\noindent{\textbf{TL;DR:} Many LLM papers use the label ``RL'' to describe fundamentally different decision processes. Decision-Process Cards make those differences explicit and help align claims with evidence.}

\section{Introduction}

Interpreting reward gains in LLM post-training requires specifying the decision process. A math model trained with GRPO-style updates, a DPO-tuned assistant, a browser agent improved from traces, and an inference-time search system can all be described with RL-adjacent language, but they do not improve the same decision process. Treating them as interchangeable ``RL improvements'' can let papers imply exploration, reasoning, control, or safe adaptation without evidence for those stronger claims.

The standard LLM training stack combines several learning objectives. Pretraining optimizes next-token likelihood; supervised instruction tuning imitates demonstrations; preference tuning, RLHF, RL from AI feedback, and RL with verifiable rewards then favor outputs preferred by humans or AI judges, or scored highly by reward models or programmatic verifiers \citep{ziegler2019fine,stiennon2020learning,ouyang2022training,bai2022helpful,bai2022constitutional,lee2024rlaif}. Direct preference methods replace online reward optimization with stable fixed-data objectives derived from preference-RL ideas \citep{rafailov2023dpo,azar2023general,ethayarajh2024kto,zhao2023slic,yuan2023rrhf,hong2024orpo,meng2024simpo}; reasoning systems also use verifier-backed training recipes \citep{shao2024deepseekmath,deepseekai2025r1,kimi2025k15,yu2025dapo,liu2025prorl,lambert2024tulu3}.

Optimizer names alone do not identify what has improved. RL in LLM systems is not one object: it includes reward-driven policy optimization, fixed-data preference fitting derived from regularized RL, search and memory-based methods that use RL concepts without policy updates, and non-RL comparators. The work reviewed here shows uneven maturity: KL-regularized response optimization, preference losses, RLVR, and several safe/agent RL lines have detailed methods, while claims involving state, support, uncertainty, temporal abstraction, constraints, model-based control, or adaptation remain weakly standardized. Evidence from KL-regularized RLHF, verifier-based RLVR systems such as DeepSeekMath \citep{shao2024deepseekmath} and DeepSeek-R1 \citep{deepseekai2025r1}, and process-supervision methods such as PRM800K \citep{lightman2023verify} illustrates the technical development of language-model RL. The boundaries between the claims supported by these methods, however, often remain implicit.

This paper argues that those boundaries should be made explicit. We propose a \emph{Decision-Process Card (DPC)}, a compact reporting framework that describes the decision process underlying an empirical claim. Rather than treating \textit{RL} as a single category, the DPC records the aspects of the decision problem that determine what conclusions a result can support: the state or belief representation, action granularity, reward and cost sources, data support, value and uncertainty objects, model interface, and adaptation surface. The DPC provides a common vocabulary for distinguishing forms of optimization and control grouped under the same label. It neither imposes a single definition of RL nor requires every paper to solve every RL challenge.

The DPC bounds claims by the available evidence. A method trained only on fixed preference data may provide strong evidence for preference alignment without supporting claims about exploration. A verifier-driven reasoning system may show improvement against a particular reward signal without establishing robustness to verifier failures. A tool-using agent may improve task completion while leaving questions of deployment safety, adaptation, or long-horizon control unresolved. These are not shortcomings of the methods themselves; they are differences in the claims that the available evidence can justify.

\paragraph{Position and contributions.}
We argue that every paper that applies RL, or an RL-derived objective, to LLMs should attach a Decision-Process Card to each RL or agentic claim, and that reviewers should treat a missing field as a cap on what the claim can support rather than as a penalty on the paper. The paper makes five contributions:
\begin{itemize}\itemsep0pt
\item a tiered DPC schema, with a minimum and an extended field set for each claim tier (Section~\ref{sec:dpc});
\item a stage-level test and taxonomy that separate reward-driven policy updates from fixed-data preference fitting, search and memory, and non-RL comparators (Section~\ref{sec:taxonomy});
\item worked claim ceilings for DPO, GRPO-style RLVR, and an agent-training framework, together with the conditions under which completion RLHF reduces to a contextual bandit (Sections~\ref{sec:audit} and~\ref{sec:formal});
\item a qualitative claim audit whose findings are mapped to specific DPC fields and tiers (Sections~\ref{sec:evidence} and~\ref{sec:gaps}); and
\item recommendations for authors, reviewers, benchmark builders, and deployers, a five-question reviewer rubric, a blank card template (Appendix~\ref{app:template}), and a discussion of alternative views (Sections~\ref{sec:recommendations} and~\ref{sec:alternatives}).
\end{itemize}

\section{Related Reporting Standards}
\label{sec:related}

The DPC builds on existing reporting cards. Model Cards document trained models and intended-use evaluation \citep{mitchell2019modelcards}; Datasheets document dataset motivation, composition, collection, and use \citep{gebru2021datasheets}; Reward Reports document deployed and iteratively updated systems by tracking what they optimize over time \citep{gilbert2022rewardreports}; RewardBench evaluates reward models for language modeling \citep{lambert2024rewardbench}; and LLM system cards have already been used to document model capabilities, risks, and safeguards for GPT-4o and OpenAI o1 \citep{openai2024gpt4osystemcard,openai2024o1systemcard}. The DPC differs in its unit and purpose. It is attached to a paper's RL or agentic claim and tiered by claim strength. It bounds what a result supports about a decision process, extending beyond documentation of a model, dataset, deployed system, or reward model alone.

\section{Decision-Process Cards}
\label{sec:dpc}

A Decision-Process Card is a short report attached to a language-model RL claim. It asks authors to specify the decision process on which the claim depends, without requiring them to solve all RL problems. It also lets search, imitation, or preference-fitting papers state their results without being judged against an inappropriate online-RL standard.

Table~\ref{tab:dpc} gives the card schema. The third column explains which unsupported inference each field helps identify. A missing field matters only when the paper's claim depends on it.

\begin{table}[t]
\centering
\small
\renewcommand{\arraystretch}{1.3}
\resizebox{\linewidth}{!}{
\begin{tabular}{p{0.21\linewidth}p{0.34\linewidth}p{0.39\linewidth}}
\toprule
DPC field & Reportable object & Why reviewers need it \\
\midrule
Claim tier & Response/preference alignment; RL with verifiable rewards; tool/memory agent RL; deployed/adaptive agent; non-RL search, memory, or in-context adaptation & Prevents one-shot response tuning from being read as agentic control, and search or memory from being read as policy learning \\
State or belief & Prompt, prefix, observation history, external state, memory, hidden task/user variables, stale information & Separates completion MDPs from POMDP control and personalization \\
Action granularity and horizon & Token, response, rationale, tool, plan, option, memory write, termination; discount or horizon convention & Exposes whether credit and return semantics are assigned at the correct time scale \\
Reward and cost & Human/AI preference, reward model, verifier, process reward, environment success, learned or specified safety/resource/privacy cost, judge-policy relation & Makes proxy validity, constraint semantics, and reward hacking inspectable \\
Prompt/task support & Prompt/task distribution, behavior policy, task strata, user/domain coverage, online query process & Prevents broad prompt coverage from standing in for response or trajectory coverage \\
Response/trajectory support & Logged alternatives, base-policy support, pass@k or likelihood reachability, trajectory/tool-state coverage, unsupported-action flags & Converts offline and RLVR claims into auditable support claims \\
Value and uncertainty & Critic target, process/value model, reward/verifier uncertainty, distributional or ensemble estimate, calibration check & Distinguishes diversity sampling from epistemic exploration and calibrated risk \\
Model interface & Transition, observation, reward, and cost models; planning operator; model-bias or sim-to-real check & Distinguishes search over text from model-based control \\
Adaptation surface & Conditioning, scratchpad, retrieval or memory write, tool state, reward or judge model, tool policy, adapters/weights, thresholds, rollback target & Separates context, memory mutation, weight updates, and rollback scopes \\
Policy and evaluation scope & Policy class or controller that changes; evaluation or deployment distribution on which the improvement is claimed & Ties the gain to the evaluated policy and distribution instead of to general capability \\
\bottomrule
\end{tabular}}
\vspace{0.01pt}
\caption{The Decision-Process Card (DPC). Fields can be marked not applicable, but omissions constrain the claim.}
\label{tab:dpc}
\end{table}

\begin{figure}[t]
\centering
\setlength{\tabcolsep}{3pt}
\renewcommand{\arraystretch}{1.08}
\resizebox{\linewidth}{!}{%
\begin{tabular}{@{}c c c@{}}
\dpcboxbluew{\textbf{Claim tier}\\fixed-data preference optimization derived from regularized RL}{0.78cm}{0.30\linewidth}
&
\dpcboxgreenw{\textbf{Decision variable}\\policy weights over prompt-conditioned responses}{0.78cm}{0.30\linewidth}
&
\dpcboxgoldw{\textbf{Claim ceiling}\\preference alignment under data and support assumptions}{0.78cm}{0.30\linewidth}
\\[2pt]
\dpcboxgrayw{\textbf{State/action}\\prompt context; whole responses or response pairs}{0.72cm}{0.30\linewidth}
&
\dpcboxgrayw{\textbf{Reward or judge}\\logged pairwise preferences; report any LLM judge used for labels or evaluation}{0.72cm}{0.30\linewidth}
&
\dpcboxgrayw{\textbf{Support}\\prompt/task coverage separate from response alternative \& base-policy reach}{0.72cm}{0.30\linewidth}
\\[2pt]
\dpcboxgrayw{\textbf{Value/model}\\no learned critic or transition model in the standard objective}{0.72cm}{0.30\linewidth}
&
\dpcboxgrayw{\textbf{Adaptation}\\persistent weight update; no memory write or environment rollback claim}{0.72cm}{0.30\linewidth}
&
\dpcboxgrayw{\textbf{Overread blocked}\\exploration, online control, and deployed-agent adaptation}{0.72cm}{0.30\linewidth}
\end{tabular}}

\caption{\textbf{Reading a DPC.} This example fills in the fields introduced in Table~\ref{tab:dpc} for a fixed-data preference-optimization method. The left column identifies the claim tier and state/action abstraction. The center column specifies what was optimized and how adaptation occurs. The right column states the evidence required for the claim and the stronger claims that remain unjustified. Each field distinguishes conclusions supported by the evidence from unsupported interpretations.}
\label{fig:dpc-example}
\end{figure}

Figure~\ref{fig:dpc-example} illustrates a DPO-style claim. The paper can support fixed-data preference alignment; exploration, deployed control, and safe adaptation require additional reporting and evidence.

The card is tiered. A completion-only DPO or RLHF paper need not learn a world model, but should report the preference data source, reference policy, behavior distribution, reward or judge validity assumptions, and support limitations. An RLVR paper should additionally report verifier coverage, false-positive and false-negative risks, base-policy pass@k or reachability, entropy collapse, length effects, and reward normalization choices. A tool or memory agent paper should report observation traces, external environment state, tool side effects, action hierarchy, cumulative costs, off-policy trace reuse, environment versioning, and reset assumptions. A paper whose gains come from search, memory, or in-context adaptation without a reward-driven policy update should report the search operator or context-update rule, memory contents and lifetime, and an explicit statement that no reward-driven weight update occurred, so that the result is not read as learned policy improvement. A deployed or continual agent should further report privacy-preserving trace storage, reward or preference drift monitoring, update surfaces, evidence thresholds, and rollback protocols. The claim tiers describe how far a claim reaches; they are a different axis from the stage types of Section~\ref{sec:taxonomy}, which describe the mechanism that changed behavior, and that section relates the two.

Two fields need explicit separation. First, action granularity is not the discount factor: the action field says what can be chosen, while the horizon or discount convention says how returns assign credit over time. Second, the adaptation field separates context changes, memory writes, tool-state changes, reward or judge-model updates, and persistent weight or adapter updates. Rolling back a checkpoint does not delete deployed memory, and deleting a memory entry does not undo a weight update.

Reward and judge fields should also expose the relation between the evaluator and the trained policy. If an LLM supplies preference labels, rewards, verifier judgments, or evaluation scores, the DPC should identify the judge model family and prompt or rubric. It should also report calibration or disagreement checks and any shared training data, model lineage, or deployment incentives with the policy. This matters because LLM-as-judge evaluations can exhibit self-preference and shared blind spots \citep{panickssery2024selfpref,chehbouni2025llmjudges}.

The DPC is a reporting and review standard that accommodates different optimizers. It asks authors and reviewers to match the strength of the claim to the reported decision process. If a paper only tunes a response distribution, the DPC should make that clear. If it claims agentic RL, the card should make the state, support, costs, and adaptation path explicit enough for reviewers to assess the claim.

For a claim about a policy or agent, a DPC should specify the following objects where applicable:
\[
\mathsf{DPC} =
\left(
\mathsf{tier},
\mathcal{O},
\mathcal{H},
\mathcal{B},
\mathcal{A},
\Pi,
\mathcal{D}_{\mathrm{data}},
R,
\mathcal{C},
\mathcal{U},
\mathcal{M},
\mathcal{E},
\mathcal{U}_{\mathrm{adapt}}
\right).
\]
Here $\mathsf{tier}$ is the claim tier; $\mathcal{O}$ is the observation space; $\mathcal{H}$ is the logged history or trace space; $\mathcal{B}$ is a belief or state representation when one is claimed; $\mathcal{A}$ is the action space and granularity; $\Pi$ is the policy class or controller; $\mathcal{D}_{\mathrm{data}}$ records the behavior, prompt, trajectory, or preference data source; $R$ is the reward, preference, verifier, or score source; $\mathcal{C}$ is the set of cost or constraint channels; $\mathcal{U}$ is the uncertainty object; $\mathcal{M}$ is any transition, observation, reward, or cost model used for planning; $\mathcal{E}$ is the evaluation/deployment distribution; and $\mathcal{U}_{\mathrm{adapt}}$ records update surfaces, evidence thresholds, and rollback mechanisms.

The DPC is intentionally partial. A completion-only DPO paper can set $\mathcal{M}$ to not applicable and restrict $\mathcal{U}_{\mathrm{adapt}}$ to a persistent weight update (no memory write, tool policy, or deployment-time update surface), while still reporting $\mathcal{D}_{\mathrm{data}}$, preference provenance, reference policy, and support limits. A deployed tool-agent paper cannot omit $\mathcal{H}$, $\mathcal{A}$, $\mathcal{C}$, environment versioning, reset assumptions, or rollback without weakening deployed-control claims.

The tuple and Table~\ref{tab:dpc} are two views of the same card. Claim tier maps to $\mathsf{tier}$; state or belief to $\mathcal{O}$, $\mathcal{H}$, and $\mathcal{B}$; action granularity and horizon to $\mathcal{A}$; reward and cost to $R$ and $\mathcal{C}$; prompt/task support and response/trajectory support to $\mathcal{D}_{\mathrm{data}}$; value and uncertainty to $\mathcal{U}$; model interface to $\mathcal{M}$; and adaptation surface to $\mathcal{U}_{\mathrm{adapt}}$. The policy class $\Pi$ and evaluation distribution $\mathcal{E}$ map to the policy and evaluation scope row.

Table~\ref{tab:dpc-tiers} translates that partial template into minimum and extended fields by claim tier. The table prevents a single checklist from replacing claim-dependent reporting: response-level alignment has a different reporting floor than deployed adaptation.

\begin{table}[t]
\centering
\small
\resizebox{\linewidth}{!}{
\begin{tabular}{p{0.22\linewidth}p{0.33\linewidth}p{0.38\linewidth}}
\toprule
Claim tier & Minimum DPC fields & Extended fields when claims require them \\
\midrule
Response/preference alignment & Prompt distribution; response action; preference source; reference policy; behavior/preference data provenance; support caveats & Reward-model calibration; judge disagreement; reward overoptimization checks; online query process \\
RL with verifiable rewards & Above plus verifier definition; reward normalization; base-policy support; entropy/length dynamics; domain coverage & Process rewards; value estimates; verifier uncertainty; cross-domain transfer; compute per reward improvement \\
Tool/memory agent RL & Observation trace; external state; tool/action schema; environment version; reward/cost sources; reset/replay assumptions; trace support & Model interface; off-policy evaluation; cost frontiers; side-effect audit; hierarchical actions/options \\
Deployed/adaptive agent & Above plus update surface; privacy boundary; drift monitoring; evidence threshold; rollback trigger; cumulative constraint budget & Statistical monitoring; subgroup/task-family reporting; user-specific constraints; incident response workflow \\
\midrule
Search, memory, or in-context adaptation (no reward-driven update) & Search operator or context-update rule; evaluator or verifier used inside the loop; memory contents and lifetime; data and trajectory support; evaluation distribution; explicit statement that no reward-driven weight update occurred & Inference-time compute budget; comparison to best-of-$N$ or non-adaptive baselines; memory write policy and privacy boundary; memory rollback \\
\bottomrule
\end{tabular}}
\caption{Tiered DPC requirements. The standard is claim-dependent, not one-size-fits-all. The last row is a parallel track for claims about search, memory, or in-context adaptation; it applies in place of the reward-driven rows unless the paper also trains a policy.}
\label{tab:dpc-tiers}
\end{table}

Appendix~\ref{app:template} gives a blank card with the per-tier minimum fields marked, Appendix~\ref{app:field-semantics} gives the semantics of each field, and Appendix~\ref{app:core-evolution} traces each field to the RL lesson that motivates it.

\dpctakeaway{The DPC does not rank papers by how many RL concepts they use. It bounds the claim: response alignment can be strong without a world model, while agentic or adaptive claims need state, support, cost, uncertainty, model, and update-surface evidence.}

\section{Review-relevant stage distinctions}
\label{sec:taxonomy}

The taxonomy classifies individual stages within LLM pipelines. Constitutional AI includes critique and AI-feedback RL stages \citep{bai2022constitutional}; WebGPT combines imitation, browsing actions, reward modeling, and RLHF \citep{nakano2021webgpt}; Llama 2 and Tulu 3 mix SFT, preference optimization, rejection or filtering stages, and RLHF/RLVR components \citep{touvron2023llama2,lambert2024tulu3}. A system name is therefore not an RL classification.

\paragraph{Stage-level test.}
A stage supports reward-driven policy/control claims only when all five objects are present or explicitly approximated:
\begin{enumerate}
\item a policy, controller, or learned decision rule whose future actions change;
\item a reward, return, cost, or preference functional that evaluates decisions;
\item a data-generating distribution, stated as on-policy, off-policy, fixed-data, simulated, or mixed;
\item an update that performs policy improvement, control improvement, or value learning used for such improvement;
\item an evaluation distribution under which the improved policy or controller is claimed to perform better.
\end{enumerate}
Reward models, critics, verifiers, search procedures, or memories are not sufficient by themselves. They are components of a decision process unless they are coupled to a reward-driven policy update.

Table~\ref{tab:classes} turns this test into review categories. The relevant distinction is which stage changes a policy or controller under reward, cost, or preference feedback.

\begin{table}[t]
\centering
\small
\renewcommand{\arraystretch}{1.4}
\resizebox{\linewidth}{!}{
\begin{tabular}{p{0.16\linewidth}p{0.30\linewidth}p{0.25\linewidth}p{0.23\linewidth}}
\toprule
Stage type & Criterion & Examples & Claim that remains valid \\
\midrule
Reward-driven policy/control optimization & Reward/preference/cost-driven policy or control improvement under a stated data process & PPO-RLHF, ReMax~\citep{li2023remax}, RLOO~\citep{ahmadian2024rloo}, GRPO/RLVR, SCoRe, OREO, AgentGym-RL, Agent Lightning, LOOP, constrained RLHF stages & Policy was optimized for a specified decision objective \\
Fixed-data preference optimization derived from regularized RL & Objective is derived from regularized RL or preference RL, but training is fixed-data supervised/direct fitting & DPO, IPO, KTO, SLiC-HF, RRHF, ORPO, SimPO, $\chi$PO & Preference alignment under dataset/support assumptions \\
Search, memory, or sequence modeling without reward-driven policy updates & Uses search, trajectories, rewards, memory, or RL algorithms without a reward-driven policy update for the stage & Decision Transformer, Trajectory Transformer, Algorithm Distillation, ICPI, ReAct, Tree-of-Thoughts, Reflexion, Voyager stages & Sequence modeling, search, in-context adaptation, or memory improves behavior under stated conditions \\
Non-RL comparator & Likelihood-only training, imitation, filtering, selection, or evaluation without a policy update & Pretraining, SFT, rejection sampling, best-of-$N$ inference & Feedback or data selection affected outputs, but no RL update occurred \\
\bottomrule
\end{tabular}}
\caption{Stage-level distinctions used in the DPC. A full system can contain several rows.}
\label{tab:classes}
\end{table}

Boundary cases clarify these distinctions. Decision Transformer trains a return-conditioned sequence model on offline trajectories, and Trajectory Transformer models trajectory tokens for planning \citep{chen2021decisiontransformer,janner2021trajectory}. They are useful comparators because they show how far trajectory modeling can go without online policy improvement. STaR filters sampled rationales and fine-tunes on successful traces; Quiet-STaR uses a REINFORCE-style loss over latent thought tokens whose reward is future-token prediction improvement \citep{zelikman2022star,zelikman2024quiet}. Reflexion calls memory feedback ``verbal reinforcement learning,'' but without a reward-driven weight update it is best reported as in-context adaptation or memory-based search \citep{shinn2023reflexion}. SCoRe-style self-correction is a reward-driven policy-improvement stage when a policy is trained against multi-turn correction rewards \citep{kumar2024score}.

\paragraph{Stage types and claim tiers.}
The stage types of Table~\ref{tab:classes} and the claim tiers of Table~\ref{tab:dpc-tiers} are different axes. The stage type says which mechanism changed behavior; the claim tier says how far the claim reaches. A reward-driven stage can sit in any of the reward-driven tiers depending on its scope: a GRPO run on static math prompts is an RLVR-tier claim, while the same optimizer applied to a browser agent is a tool-agent claim. A fixed-data preference stage normally sits in the response/preference tier. Search, memory, and in-context methods use the non-RL adaptation tier, and move to the deployed tier only when memory or other state persists across users or sessions. Non-RL comparators need no tier of their own; they are reported as baselines for whichever tier the paper's main claim occupies. A system with several stages receives one card per stage on whose claim it relies. Appendix~\ref{app:boundary} gives a fuller boundary-case table.

\section{Worked DPC claim ceilings}
\label{sec:audit}

Figure~\ref{fig:dpc-example} showed one card for a DPO-style claim. Table~\ref{tab:audit} shows how the DPC changes interpretation for three representative claim types. The goal is to clarify each paper's supported claim and identify interpretations that require further evidence, without ranking the papers.

\begin{table}[t]
\centering
\small
\renewcommand{\arraystretch}{1.3}
\resizebox{\linewidth}{!}{
\begin{tabular}{p{0.13\linewidth}p{0.28\linewidth}p{0.21\linewidth}p{0.22\linewidth}}
\toprule
Representative case & Decision process exposed by DPC & Strongest claim supported & Common overread blocked \\
\midrule
DPO \citep{rafailov2023dpo} & Prompt-conditioned responses, pairwise preference data, reference policy, fixed-data log-ratio loss; no online query/environment loop in the standard objective & Fixed-data preference alignment under comparison-data and support assumptions & Exploration, online control, or safe deployment adaptation \\
GRPO math \citep{shao2024deepseekmath} & Prompt-level groups of sampled solutions, verifier rewards, group-relative advantages, reference regularization; verifier and base-policy support must be checked & Verifier-reward policy improvement for covered math tasks & Broad reasoning capacity or agentic competence under shifted verifiers \\
Agent Lightning \citep{luo2025agentlightning} & Agent traces, observations/actions, reward service, credit assignment interface, and training of agent policies from interaction data & Trace-level agent policy improvement in the specified environments & Deployed persistent control without cost, versioning, replay, uncertainty, or rollback evidence \\
\bottomrule
\end{tabular}}
\vspace{1pt}
\caption{Worked DPC claim ceilings. The card turns an optimizer or method name into a bounded evidence claim.}
\label{tab:audit}
\end{table}

Consider the broad statement ``GRPO improves reasoning.'' A DPC-bounded version is narrower: GRPO improved verifier-reward performance on covered math prompts under the reported base-policy support, verifier behavior, sampling rule, and length/entropy dynamics. It does not by itself establish broad reasoning capacity, competence under verifier shift, or deployed agentic control.

Table~\ref{tab:grpo-card} fills in every field for this GRPO/RLVR claim, to show how a full card differs from the full DPO card of Table~\ref{tab:dpo-full-dpc} in Appendix~\ref{app:methods}; the two differ mainly in the reward, support, and value rows.

\begin{table}[t]
\centering
\footnotesize
\renewcommand{\arraystretch}{1.2}
\resizebox{\linewidth}{!}{
\begin{tabular}{p{0.17\linewidth}p{0.40\linewidth}p{0.37\linewidth}}
\toprule
DPC field & GRPO/RLVR math entry \citep{shao2024deepseekmath} & Claim consequence \\
\midrule
Claim tier & RL with verifiable rewards; reward-driven policy optimization stage & Supports verifier-reward improvement, not preference alignment or agentic control \\
State or belief & Prompt and generated prefix; no external state & Completion-level view holds only while there are no tools, users, or memory \\
Action and horizon & Whole sampled solution in a group of $G$ samples; terminal verifier reward & No claims about step-level credit or temporally extended actions \\
Reward and cost & Programmatic answer checker; report false positives and negatives and any format reward & Gains are bounded by verifier validity and say nothing about verifier shift \\
Prompt/task support & Math prompt sets with difficulty and domain strata reported & No transfer to other domains without a cross-domain evaluation \\
Response/trajectory support & Base-policy pass@$k$ reachability; entropy and length dynamics & Separates ``new capability'' from sharpening of responses the base policy could already reach \\
Value and uncertainty & Critic-free group-relative baseline; no calibrated uncertainty over the verifier & No claims about calibrated risk or epistemic exploration \\
Model interface & No learned transition, reward, or cost model & Model-based control claims are out of scope \\
Adaptation surface & Persistent weight update; no memory, tool, or deployment-time surface & Rollback means restoring a checkpoint only \\
Policy and evaluation scope & Policy initialized from the base or SFT model; held-out math benchmarks with pass@1 and pass@$k$ & The claim is limited to those benchmarks and decoding settings \\
\midrule
Claim ceiling & Verifier-reward improvement on covered math prompts under the reported support and verifier behavior & Broad reasoning capacity, robustness to verifier shift, and agentic competence need additional fields \\
\bottomrule
\end{tabular}}
\caption{A compact field-by-field DPC for a GRPO/RLVR math claim.}
\label{tab:grpo-card}
\end{table}

\section{When completion RLHF is a contextual bandit}
\label{sec:formal}

Autoregressive generation can be written as a token-level decision process: for prompt $x$, state is $s_t=(x,y_{<t})$, action is token $a_t=y_t$, transition is deterministic concatenation, and terminal reward is $R(x,y_{1:T})$. Under a whole-response action abstraction, this collapses to a contextual bandit if the following conditions hold:
\begin{enumerate}
\item prompts $x\sim \mathcal{D}$ are independent episodes;
\item the action is a full response $y$ sampled from $\pi_\theta(\cdot\mid x)$;
\item reward or judge scoring is a terminal function $R(x,y)$ fixed within the episode or update batch, with no external state change during generation;
\item policy updates occur only between episodes;
\item there are no tool calls, user turns, memory writes, or irreversible side effects inside the episode.
\end{enumerate}
Then the KL-regularized response-level objective is
\begin{equation}
\max_{\pi_\theta}
\mathbb{E}_{x\sim \mathcal{D},\,y\sim \pi_\theta(\cdot\mid x)}
\left[
R(x,y)-\beta \log \frac{\pi_\theta(y\mid x)}{\pi_{\mathrm{ref}}(y\mid x)}
\right].
\label{eq:klrlhf}
\end{equation}
These assumptions explain why early RLHF and many RLVR tasks are tractable: internal token dynamics are known, prompts can be reset, pretrained support is strong, and rewards are terminal or weakly shaped \citep{ziegler2019fine,stiennon2020learning,ouyang2022training,shao2024deepseekmath}. These settings remain a special subclass of reward-driven policy optimization. If the reward model or judge changes between update batches, each frozen snapshot can still be analyzed as response-level optimization. The overall training process is nonstationary, so authors should report reward-model versioning, data refreshes, and drift checks. Tool actions, process rewards with causal claims, interactive users, persistent memory, environment drift, and online adaptation break the contextual-bandit reduction and require more DPC fields; Appendix~\ref{app:bandit} maps each of these failures to the condition it violates, and Appendix~\ref{app:agent-interface} gives the POMDP/CMDP interface that replaces it.

KL regularization has two distinct uses here. RLHF often penalizes divergence from a fixed reference policy, which anchors the aligned policy to a pretrained or supervised model and limits behavioral drift in a response-level objective. PPO and TRPO instead compare the current update to a recent or previous policy to stabilize policy-gradient optimization \citep{peters2010reps,schulman2015trpo,schulman2017ppo}. The mathematics is related, but the review question differs: fixed-reference KL helps interpret alignment drift, while old-policy KL or clipping addresses update stability. Neither is a safety proof or a support guarantee.

Direct preference optimization illustrates why the DPC must separate derivation from the training loop. The DPO derivation depends on a regularized preference objective and comparison-model assumptions; the usual optimization is fixed-data classification, not on-policy RL \citep{rafailov2023dpo,azar2023general}. Online IPO and Nash learning move back toward online preference and game learning by sampling from current or mixture policies \citep{calandriello2024online,wen2024nash}. Dueling-bandit and preference-based RL perspectives make the missing online query, regret, and uncertainty structure explicit \citep{yue2009dueling,wirth2017preference}. Appendix~\ref{app:mathchecks} gives the PPO and DPO equations because their mathematical details matter for audit, but the main-text claim is simpler: derivation from RL does not make a fixed-data training loop an online-control result.

Support and constraint semantics, which the reduction hides, are treated with the other reporting requirements in Section~\ref{sec:gaps}.

\section{Evidence audit: what current language-model RL work already shows}
\label{sec:evidence}

Our qualitative review finds technical development across language-model RL regimes, with uneven maturity and limited standardization of claims. Table~\ref{tab:reading-audit-protocol} states how the reading pass was used: as a claim audit over representative method families and nearby counterexamples, not as an exhaustive benchmark or paper census. This distinction matters because the paper's evidence supports a reporting standard and claim ceilings, not numeric maturity scores or prevalence estimates.

Across the literature we reviewed, five recurring findings emerged:

\begin{enumerate}

\item \textbf{Reward sources are usually identifiable, but identifying a source is not validating it.} The reviewed results use explicit optimization targets such as human or AI preferences, programmatic verifiers, process-supervision labels, or environment success signals; the evidence that these targets measure what the claim needs is a separate matter.

\item \textbf{Support matters.} Many reported improvements depend on base-policy reachability, logged alternatives, or dataset coverage. Pass@k, likelihood, and support analyses therefore help establish the scope of these improvements.

\item \textbf{Value-free methods do not eliminate value considerations.} Algorithms such as GRPO and RLOO \citep{shao2024deepseekmath,ahmadian2024rloo} reduce the cost of critic estimation at LLM scale, but they do not imply that value estimation, uncertainty, or credit assignment have become irrelevant.

\item \textbf{Agent settings reveal decision-process structure.} Tool use, memory, environment interaction, side effects, costs, replay, and reset semantics are often explicit in agent systems even when they remain implicit in completion-based RL.

\item \textbf{Not all adaptation is RL.} Context engineering, search, memory retrieval, filtering, and sequence modeling can improve performance without constituting reward-driven policy or control updates. Interpreting a claim requires distinguishing these mechanisms.
\end{enumerate}

Together, these findings suggest a reporting problem: different forms of optimization, adaptation, and control share an RL label while relying on different assumptions and supporting different conclusions. Table~\ref{tab:maturity} links each regime's technical development to the evidence needed for stronger claims. We do not assign numeric maturity scores to it, because the representative audit provides no basis for such ratings.


\begin{table}[t]
\centering
\small
\renewcommand{\arraystretch}{1.15}
\resizebox{\linewidth}{!}{
\begin{tabular}{p{0.20\linewidth}p{0.70\linewidth}}
\toprule
Audit item & Main-paper use \\
\midrule
Corpus & Representative language-model RL, preference, RLVR, process-reward, agent, safe-alignment, and sequence/adaptation papers captured in the evidence base for this paper \\
Coding fields & Stage optimized; state/belief; action granularity; reward/cost or judge; prompt/task support; response/trajectory support; value/uncertainty; model interface; adaptation surface \\
Gap check & Nearby work was checked before retaining a requirement, so the paper avoids claims such as ``no values exist'' or ``agents lack planning'' \\
Output & A claim ceiling: what the result supports, what it does not support, and which missing field blocks the stronger inference \\
Limitation & Qualitative and representative; not an exhaustive benchmark, not a census, and not evidence that the proposed card already improves reviewer decisions \\
\bottomrule
\end{tabular}}
\caption{Audit protocol used to convert the literature reading into DPC requirements.}
\label{tab:reading-audit-protocol}
\end{table}

\begin{table}[t]
\centering
\small
\renewcommand{\arraystretch}{1.3}
\resizebox{\linewidth}{!}{
\begin{tabular}{p{0.18\linewidth}p{0.38\linewidth}p{0.37\linewidth}}
\toprule
Regime & What is mature or emerging & What the DPC prevents reviewers from overreading \\
\midrule
KL/preference post-training & PPO-RLHF, RLAIF, reward models, direct preference losses, online preference/game variants & Response preference improvement is not automatically exploration, stateful control, or safe adaptation \\
RL with verifiable rewards & GRPO/RLVR, DAPO, Kimi k1.5, ProRL, iGRPO, RLVR mechanism studies & Verifier reward gains are not automatically broad reasoning capacity or agentic competence under shifted verifiers or tasks \\
Process rewards and values & PRMs, Math-Shepherd, Rewarding Progress, OREO, GenAC, HCAPO, RLVMR & Dense process reward is not automatically policy-invariant credit or calibrated value \\
Safe alignment & Safe RLHF, constrained overoptimization, natural-language constraints, certifiable and primal-dual safe RLHF & Scalar harmlessness or KL is not a long-horizon constraint guarantee \\
Tool and memory agents & WebGPT, WebShop, LOOP, AgentGym-RL, Agent Lightning, RWML, SimpleTIR, AutoTIR, search-agent RL & Task success is not interpretable without trace, state, cost, support, and reset semantics \\
Sequence and in-context adaptation & Decision/Trajectory Transformers, Gato, Algorithm Distillation, ICPI, Reflexion, ReAct, ToT, Voyager, SCoRe & Context conditioning, search, memory, and policy improvement are distinct mechanisms \\
\bottomrule
\end{tabular}}
\vspace{0.1pt}
\caption{Maturity map. The paper's claim is uneven maturity and weak standardization, not that LLM RL reduces to PPO.}
\label{tab:maturity}
\end{table}

The rows of Table~\ref{tab:maturity} separate method development from the conclusions it supports. Reviewers can use the final column to identify stronger interpretations that require additional evidence. Appendices~\ref{app:reading-pass} and~\ref{app:objective-comparison} give the reading pass and the method-family comparison behind this audit, and Section~\ref{sec:gaps} turns its findings into reporting requirements.

\section{From literature gaps to reporting requirements}
\label{sec:gaps}

The retained requirements are checked against nearby work before being kept. They are phrased as reporting and design requirements rather than claims that the research problem is untouched. Broad claims such as ``LLM RL lacks values,'' ``agents lack planning,'' or ``alignment has no constraints'' were rejected during this process. This check suggests that existing work addresses parts of these gaps, while reporting can leave the scope of a claim unclear; Appendix~\ref{app:duplicate} provides the full duplicate-check map. Table~\ref{tab:gap-map} maps each retained requirement to the Table~\ref{tab:dpc} field and Table~\ref{tab:dpc-tiers} tier it belongs to; the paragraphs that follow give the nearby work that narrowed each one.

\begin{table}[t]
\centering
\small
\renewcommand{\arraystretch}{1.25}
\resizebox{\linewidth}{!}{
\begin{tabular}{p{0.20\linewidth}p{0.19\linewidth}p{0.17\linewidth}p{0.36\linewidth}}
\toprule
Gap & DPC field(s) & Tier(s) & Reporting requirement \\
\midrule
Credit assignment outside verifier-friendly domains & Reward and cost; value and uncertainty & RLVR (extended); tool/memory agent & How intermediate credit is calibrated to terminal reward or cost, and whether the dense signal preserves, predicts, or changes the intended objective \\
Epistemic exploration & Value and uncertainty; reward and cost & RLVR; tool/memory agent & Which uncertainty matters, how it is estimated, and how it allocates rollouts, verifier calls, human queries, tool use, or abstention \\
Offline support diagnostics & Prompt/task support; response/trajectory support & All reward-driven tiers & Behavior-policy provenance, task coverage, rejected alternatives, unsupported reasoning or tool states, reward extrapolation, conservative/OPE caveats \\
Persistent model-based RL & Model interface & Tool/memory agent (extended); deployed & Search over text versus learned transition, observation, reward, and cost models; uncertainty, rollout limits, model-bias checks \\
State-conditional constraints & Reward and cost & Tool/memory agent; deployed & Constraint semantics over histories: expected cost, tail risk, chance or pathwise rule, state-conditional monitor, hard shield, or benchmark proxy \\
Safe continual and test-time adaptation & Adaptation surface; policy and evaluation scope & Deployed; non-RL adaptation & Update surface, evidence threshold, privacy boundary, evaluation protocol, rollback trigger, nonstationary-user monitoring \\
Policy-aware value functions & Value and uncertainty & RLVR (extended); tool/memory agent & Target return or cost, calibration, distribution shift, Bellman or temporal consistency, uncertainty or tail estimates when safety depends on them \\
\bottomrule
\end{tabular}}
\caption{From audit gaps to DPC fields and tiers. Each row keeps only the reporting requirement that survived the duplicate check.}
\label{tab:gap-map}
\end{table}

\paragraph{Credit assignment outside verifier-friendly domains.}
PRM800K, Math-Shepherd, Rewarding Progress, OREO, GenAC, RLVMR, intrinsic belief-change rewards, HCAPO, PROGRS, and Agent Lightning address aspects of credit assignment \citep{lightman2023verify,wang2024mathshepherd,setlur2024rewarding,wang2024oreo,shan2026genac,zhang2025rlvmr,auzina2026intrinsic,tan2026hcapo,rezaei2026progrs,luo2025agentlightning}. The reviewed methods focus on step-level correctness, verifier-rich settings, or structured trajectories. Our audit identifies a remaining need for auditable credit calibration in open-ended tool, memory, user, and document tasks, where intermediate signals may diverge from terminal utility.

\paragraph{Epistemic exploration rather than sampling heuristics.}
DAPO, ProRL, Kimi k1.5, one-example RLVR, AgentGym-RL, intrinsic credit work, and exploration-hacking analyses cover sampling, entropy, curricula, prolonged training, and exploration pathologies \citep{yu2025dapo,liu2025prorl,kimi2025k15,wang2025oneexample,xi2025agentgym,auzina2026intrinsic,jang2026explorationhacking}. These methods address exploration behavior, but our audit finds limited explicit reporting of calibrated uncertainty over verifiers, tools, users, rewards, or constraints.

\paragraph{Offline support diagnostics.}
For an offline or mixed-data stage, let $d^\pi(s,a)=\sum_{t=0}^{H-1}\gamma^t\Pr_\pi(s_t=s,a_t=a)$ denote the discounted occupancy of the updated policy and $d^\mu$ the occupancy represented by the logged data. In classical offline RL, improvement claims depend on coverage when $d^\pi$ places mass where $d^\mu$ has little or none; BCQ, CQL, IQL, and MOPO address this through behavior support, pessimism, expectiles, or model-uncertainty penalties \citep{fujimoto2019bcq,kumar2020cql,kostrikov2021iql,yu2020mopo}. For language, exact support over strings cannot be enumerated, so the DPC splits approximate diagnostics into two fields. Prompt/task support covers task strata, user or domain coverage, behavior-policy provenance, and any online query process. Response/trajectory support covers logged rejected alternatives, base-policy pass@$k$ or likelihood reachability, unsupported reasoning traces, tool-state reachability, reward-model extrapolation flags, and conservative or off-policy evaluation claims. The split matters because broad prompt coverage can coexist with narrow response support, and a paper can have many rejected alternatives for a narrow prompt slice. DPO, IPO, Online IPO, OREO, RLPT, Echo Chamber, Yue et al., and pretraining/midtraining/RL analyses show that support and offline improvement are active topics \citep{rafailov2023dpo,azar2023general,calandriello2024online,wang2024oreo,li2025rlpt,petty2025echo,yue2025does}, and $\chi$PO shows pessimistic offline preference alignment entering this literature \citep{huang2024xpo}. In the reviewed offline and hybrid methods, reporting of coverage assumptions, unsupported-action diagnostics, reward extrapolation, pessimism, and off-policy evaluation varies.

\paragraph{Persistent model-based RL for language agents.}
ICPI, Tree-of-Thoughts, ReST-MCTS*, WebGPT, Agent Lightning, RWML, SimpleTIR, and AutoTIR show that planning, search, and world-model ideas are already present \citep{brooks2023icpi,yao2023tree,zhang2024restmcts,nakano2021webgpt,luo2025agentlightning,wang2026rwml,xue2025simpletir,wei2025autotir}. In our review, search and lightweight simulators are more prominent than persistent transition, reward, cost, and uncertainty models with explicit bias controls.

\paragraph{State-conditional constraints.}
CMDPs separate reward from expected cumulative costs, providing a formal starting point for Safe RLHF and constrained alignment \citep{altman1999constrained,achiam2017cpo,dai2023safe,moskovitz2023confronting}, and natural-language-constraint, UC-MOA, certifiable, primal-dual, and optimistic primal-dual work shows that constrained alignment is not absent \citep{chua2025constraints,cheng2025ucmoa,pandit2025certifiable,liu2026safeprimaldual,li2026opdsafealignment}. But LLM-agent harms may require more than expected costs: tail risks, chance constraints, pathwise prohibitions, state-conditional rules, or hard monitors. When such costs are learned from data, they inherit reward-model-like failure modes under distribution shift, so authors must provide evidence for their validity and support. The reviewed work focuses mainly on response-level safety or benchmark constraints and covers long-horizon state-conditional costs over histories less. The DPC therefore asks which constraint semantics a paper claims, rather than treating all safety as a scalar harmlessness reward; Appendix~\ref{app:mathchecks} gives the expected-cost equation and explains why it is not enough for every deployed-agent safety claim.

\paragraph{Safe continual and test-time adaptation.}
Algorithm Distillation, ICPI, Reflexion, Voyager, SCoRe, Agent Lightning, and the era-of-experience agenda study adaptation \citep{laskin2022algorithm,brooks2023icpi,shinn2023reflexion,wang2023voyager,kumar2024score,luo2025agentlightning,silver2025experience}. These mechanisms are established, but our review finds inconsistent reporting of safe update surfaces, evidence thresholds, privacy boundaries, rollback procedures, and reward-drift controls.

\paragraph{Policy-aware value functions for language actions.}
PPO critics, process reward models, OREO, GenAC, HCAPO, Rewarding Progress, and RLVMR illustrate uses of value estimation \citep{schulman2017ppo,lightman2023verify,wang2024oreo,shan2026genac,tan2026hcapo,setlur2024rewarding,zhang2025rlvmr}. Our audit identifies remaining questions about value-function calibration, policy dependence, and robustness under distribution shift in language and tool trajectories.

\section{Recommendations}
\label{sec:recommendations}

The recommendations address three groups: authors who make claims, reviewers who assess their scope, and benchmark or deployment evaluators who specify the required evidence.

Authors should include a DPC whenever a paper claims RL, agentic improvement, or adaptation. A minimal response-alignment card can be short; an agent/deployment card should include trace and safety infrastructure. The card should appear in the main paper or appendix, not only in code; Appendix~\ref{app:template} provides a blank template.

Reviewers should match claims to DPC tiers. A DPO paper can be accepted as strong preference optimization without online-RL evidence. A GRPO/RLVR paper should not be asked for a world model on static math tasks, but should be asked for verifier coverage, base support, entropy/length dynamics, and reward failures. A tool-agent paper should be asked for observation/action schemas, side effects, costs, support, reset assumptions, and rollback.

\paragraph{Reviewer rubric.}
We propose five questions to identify unsupported claims: What policy or controller changed? What generated the update data? What reward, verifier, judge, or cost signal is trusted, and why? What support or coverage evidence keeps the update inside a plausible data regime? What stronger claim is being implied, and which missing DPC field blocks it?

\begin{figure}[t]
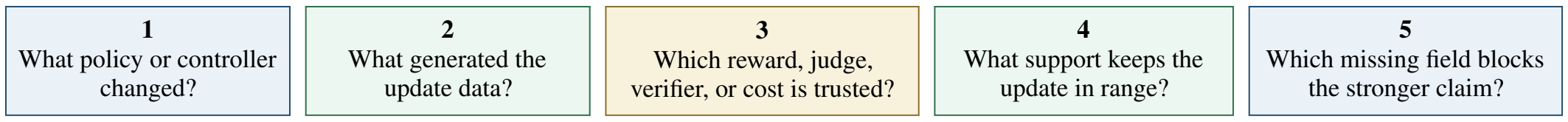

\centering
\setlength{\tabcolsep}{2pt}
\renewcommand{\arraystretch}{1.05}
\resizebox{\linewidth}{!}{%
\begin{tabular}{@{}c c c c c@{}}
\dpcboxbluew{\textbf{1}\\What policy or controller changed?}{0.82cm}{0.18\linewidth}
&
\dpcboxgreenw{\textbf{2}\\What generated the update data?}{0.82cm}{0.18\linewidth}
&
\dpcboxgoldw{\textbf{3}\\Which reward, judge, verifier, or cost is trusted?}{0.82cm}{0.20\linewidth}
&
\dpcboxgreenw{\textbf{4}\\What support keeps the update in range?}{0.82cm}{0.19\linewidth}
&
\dpcboxbluew{\textbf{5}\\Which missing field blocks the stronger claim?}{0.82cm}{0.20\linewidth}
\end{tabular}}

\caption{A compact reviewer rubric for mapping a paper's claim to missing or reported DPC fields.}
\label{fig:reviewer-rubric}
\end{figure}

Figure~\ref{fig:reviewer-rubric} converts these questions into a review flow. Reviewers first identify the claim, then the changed decision rule, and finally any missing field that limits a stronger interpretation.

Benchmark builders should expose decision-process structure: temporally extended actions, plans, tool macros, memory operations, costs, irreversible actions, environment versions, and replay protocols. Benchmarks that use LLM judges or verifiers should report construct validity, reliability, contamination controls, task-family strata, and statistical uncertainty.

Labs and open post-training recipe authors should release feasible substitutes when full disclosure is unsafe or proprietary: behavior-policy summaries, reward/verifier cards, support maps, aggregate trace schemas, constraint frontiers, calibration reports, and resource budgets. Resource budgets matter because verifier calls, human queries, rollouts, environment resets, context length, API costs, and reward serving shape which RL claims are reproducible.

Deployment studies should treat adaptation as an auditable lifecycle: permitted update surfaces, data retention, privacy boundaries, drift tests, OPE or shadow evaluation, rollback triggers, and cumulative constraint budgets. These fields matter most when user preferences, external tools, or memory states are nonstationary.

\section{Alternative Views and Limitations}
\label{sec:alternatives}

We address the objections we consider most likely, then state the limits of the evidence.

\paragraph{A reporting standard should show evidence of utility.}
This is the most serious objection. The present paper offers a qualitative claim audit and worked examples, not a reviewer trial showing that DPCs improve decisions, and the audit does not quantify how often each field is already reported. We therefore propose the DPC as a standard to be piloted rather than assumed effective, and suggest three tests: a reporting audit that codes a sample of recent LLM-RL papers for the DPC fields they already state, to measure the standardization gap; a reviewer study that compares claim-scope judgments and inter-reviewer agreement with and without a DPC; and a submission pilot at a workshop or benchmark track. Until such results exist, the contribution is a shared vocabulary and a claim-ceiling rule, not demonstrated improvement in review outcomes.

\paragraph{A DPC could become a box-ticking exercise.}
This is a risk if the card is treated as a scorecard. The intended use is claim tiering: missing fields do not lower a paper's quality score but limit which stronger interpretations reviewers should accept. The goal is therefore not to reward completeness for its own sake, but to align evidence requirements with the scope of the claim.

\paragraph{Preference optimization is enough for many useful products.}
For one-shot response selection under a stable preference distribution, DPO-family losses or KL-regularized RLHF may be appropriate. The DPC is deliberately tiered so such papers do not need agent-state machinery. The card only prevents those results from being overread as evidence about exploration, tool control, or continual adaptation.

\paragraph{Some LLM agents are better understood as search, program synthesis, or supervised sequence modeling than as RL.}
This distinction is consistent with the proposed stage-level taxonomy. ReAct, Tree-of-Thoughts, Reflexion, Voyager, Decision Transformer, and Algorithm Distillation can be valuable without being reward-driven policy-improvement stages. The DPC supports this objection by making non-RL decision processes reportable: search operator, context update, memory lifetime, trajectory data support, and evaluation distribution.

\paragraph{Full reporting may be infeasible in proprietary or safety-sensitive settings.}
The proposed standard therefore emphasizes aggregate structure such as support summaries, calibration statistics, trace schemas, and uncertainty reports, rather than raw trajectories, frontier capabilities, or sensitive deployment details. Feasible substitutes are preferable to opaque claims when complete disclosure is impossible.

\paragraph{Importing RL formalisms into language agents risks creating false rigor if equations outpace empirical grounding.}
The DPC asks authors to make the decision process explicit: what changed, what signal drove the update, and what evidence bounds the resulting claim. It does not prescribe an algorithm or Bellman formalism. Its purpose is to audit claims without requiring a particular RL ontology.

\paragraph{Limitations.}
The audit is qualitative and representative rather than a census, so its claims about uneven maturity apply to the reviewed method families. Several cited 2025--2026 works are preprints whose empirical claims are provisional (Appendix~\ref{app:limitations}). The DPC fields come from the authors' reading of the literature and have not been validated with practitioners, so the card should be treated as a first standard to be refined as agent evaluations mature.

\section{Conclusion}
\label{sec:conclusion}

Interpreting reward gains in language-model post-training, verifier training, and agent systems requires specifying how those gains arise. They can arise from preference fitting, verifier optimization, search, memory, or reward-driven policy improvement, and those mechanisms support different claims. Authors should report the decision process their RL claim depends on. Reviewers should limit the scope of claims when required fields are missing. A tiered Decision-Process Card makes that norm operational by exposing state, action, reward and cost signals, support, uncertainty, model interface, and adaptation surface only when the claim needs them. The review implication is sharper than a binary RL label: fixed-data preference fitting is not online control, verifier-reward optimization is not general agentic competence, search is not learned policy improvement, and conditioning is not safe adaptation. Section~\ref{sec:alternatives} records the objection boundaries and the limits of the evidence. Language-model reinforcement learning should be evaluated and reported in terms of the decision processes it improves, not just the objectives it optimizes.

\bibliographystyle{unsrt}
\clearpage
\bibliography{references}

\clearpage
\appendix
\section{Evidence Base, Classification Protocol, and Reading Pass}
\label{app:evidence}
\label{app:reading-pass}

\subsection{Classification protocol}
The manuscript is based on paper-level evidence rather than abstract-only classification. Separate notes were kept for language-model reinforcement-learning methods and for the core reinforcement-learning concepts those methods invoke. The protocol was not a field census; it was a guard against classifying ambiguous papers from snippets and a check on whether nearby work already addressed a claimed gap.

\paragraph{Stage-level labels.}
The paper labels stages, not system brands. PPO-RLHF, ReMax \citep{li2023remax}, RLOO \citep{ahmadian2024rloo}, GRPO/RLVR, SCoRe, OREO, AgentGym-RL, Agent Lightning, LOOP, safe RLHF stages, and most verifiable-reward reasoning training support reward-driven policy/control claims only for the optimized policy-improvement stage. DPO, IPO, KTO, SLiC-HF, RRHF, ORPO, SimPO, and $\chi$PO are fixed-data preference-optimization stages whose objectives can be motivated by regularized preference RL or offline RL, but whose common training loop is supervised/direct fitting on logged comparisons. Decision Transformer, Trajectory Transformer, Algorithm Distillation, ICPI, STaR, Reflexion, ReAct, Tree-of-Thoughts, Voyager, ReST-MCTS*, and self-rewarding LMs are boundary cases unless the stage under discussion performs reward-driven policy improvement. Pretraining, SFT, rejection sampling, and best-of-$N$ selection are non-RL comparators unless coupled to a policy update.

\paragraph{Conservative rule.}
When a paper contained several mechanisms, the classification followed the narrowest stage that was actually optimized. Constitutional AI includes critique/revision and AI-feedback RL stages \citep{bai2022constitutional}; WebGPT combines imitation, browsing actions, reward modeling, and RLHF \citep{nakano2021webgpt}; Tulu 3 includes supervised, preference, and RLVR components \citep{lambert2024tulu3}. A DPC therefore records the claimed stage, data source, and update, not merely the system name. Ambiguous cases were checked against the full paper text before classification; abstracts and snippets were not treated as sufficient.

\subsection{Reading-pass findings}
The reading pass supports three conclusions. First, it rules out a blanket claim that language-model RL is technically shallow. Several subareas have genuine RL depth: KL-regularized RLHF, RLVR, process/value methods, constrained RLHF, and agent RL. Second, the maturity is localized: the best-developed regimes are short, resettable, response-level, or verifier-friendly. Third, the field lacks shared reporting norms for the exact decision process being improved. The DPC is the paper's response to that third conclusion.

\paragraph{RL as pretraining.}
Quiet-STaR, RPT/RLP/RLPT-style work, and pretraining/RL interplay analyses turn text streams into decision problems in which thoughts, predictions, or reasoning traces receive rewards from next-token or next-segment success \citep{zelikman2024quiet,dong2025rpt,hatamizadeh2026rlp,li2025rlpt}. The lesson is not that all pretraining is RL. It is that LLMs make the boundary between environment and dataset unusually thin: the corpus can provide cheap reward-like signals, but those signals measure predictability or information gain, not necessarily downstream usefulness or safe control. A DPC for this bucket should therefore report the proxy reward, the context distribution, and whether the method claims representation improvement, reasoning improvement, or policy improvement.

\paragraph{KL-regularized RLHF and direct preference losses.}
The post-training literature is well developed at response-level preference control. Early LM RLHF and InstructGPT-style pipelines optimize a language policy against learned preference rewards with reference-policy regularization and PPO-style updates \citep{ziegler2019fine,stiennon2020learning,ouyang2022training}. DPO-family methods then exploit the structure of pairwise preference data to avoid explicit reward-model training and online RL loops \citep{rafailov2023dpo,azar2023general,ethayarajh2024kto,zhao2023slic,yuan2023rrhf,hong2024orpo,meng2024simpo}. The reading pass therefore supports a precise statement: the field has strong response-level preference optimization, but fixed-data preference fitting should not be overread as exploration, online control, or deployment adaptation. The relevant DPC fields are preference provenance, reference policy, behavior-policy support, reward/judge validity, and online data collection if present.

\paragraph{Online preference and game-based alignment.}
Online IPO and Nash-style learning show that preference optimization need not remain fixed-data; current or mixture policies can generate new comparison distributions, and game or dueling-bandit structure can become central \citep{calandriello2024online,wen2024nash,yue2009dueling,wirth2017preference}. This narrows the gap claim: the missing object is not ``online preference RL'' in general, but routine reporting of the active query process, preference noise, opponent or mixture policy, support shift, and regret or equilibrium interpretation.

\paragraph{RLVR and GRPO-style reasoning training.}
DeepSeekMath introduced GRPO as a PPO variant that avoids a learned value model by using group-relative baselines for sampled outputs to the same prompt \citep{shao2024deepseekmath}. DeepSeek-R1, DAPO, Kimi k1.5, ProRL, Tulu 3, iGRPO, one-example RL, and cross-domain studies show that RLVR can be highly effective when rewards are cheap and reliable \citep{deepseekai2025r1,yu2025dapo,kimi2025k15,liu2025prorl,lambert2024tulu3,hatamizadeh2026igrpo,wang2025oneexample,cheng2025crossdomain}. The reading pass also found mechanisms that narrow the summary claim: DAPO-style systems adjust clipping, dynamic sampling, entropy, and length handling; Echo Chamber and Yue et al. emphasize base-policy support and pass@k/pass@1 distinctions \citep{yu2025dapo,petty2025echo,yue2025does}. The DPC implication is concrete: RLVR papers should report verifier definition, verifier failure modes, base-policy reachability, entropy and length dynamics, reward normalization, and domain transfer.

\paragraph{Process rewards, values, and credit assignment.}
The literature no longer supports the claim that LLM RL lacks values. PRM800K, Math-Shepherd, Rewarding Progress, PROGRS, OREO, GenAC, HCAPO, RLVMR, and intrinsic credit-assignment work all address intermediate credit or value estimation \citep{lightman2023verify,wang2024mathshepherd,setlur2024rewarding,rezaei2026progrs,wang2024oreo,shan2026genac,tan2026hcapo,zhang2025rlvmr,auzina2026intrinsic}. What remains incomplete is calibration and semantics. A process reward may be a value proxy, an advantage-like progress measure, a curriculum, a search heuristic, or a modified objective. OREO's soft Bellman/value-learning framing is closer to offline RL than a standard PRM; Rewarding Progress is explicitly advantage-like; HCAPO uses hindsight credit for agent traces. The DPC should make authors state which object they learned and how it predicts or changes terminal utility under the trained policy.

\paragraph{Safe and constrained alignment.}
Safe RLHF and related work already import CMDP and Lagrangian ideas into LLM alignment \citep{dai2023safe,moskovitz2023confronting,chua2025constraints,cheng2025ucmoa,pandit2025certifiable,liu2026safeprimaldual,li2026opdsafealignment}. The reading pass therefore rejects the claim that safe RL is absent from LLM alignment. The surviving issue is semantic scope. Many methods constrain response-level helpfulness/harmlessness or benchmark-specific cost signals. Deployed agents raise additional constraints: cumulative privacy exposure, irreversible tool actions, user-specific obligations, resource budgets, temporal rules, and adaptation-time violations. A DPC should name which constraint semantics are claimed and where the cost model was validated.

\paragraph{Tool, memory, and world-model agents.}
WebGPT and WebShop already made browsing and shopping actions part of the decision process \citep{nakano2021webgpt,yao2022webshop}. AgentGym-RL, LOOP, Agent Lightning, Search Agents, SimpleTIR, AutoTIR, Demystifying Tool RL, and RWML show that agent RL is a real and growing bucket rather than an afterthought \citep{xi2025agentgym,chen2025loop,luo2025agentlightning,kalyan2025searchagents,xue2025simpletir,wei2025autotir,wu2026demystifying,wang2026rwml}. The key finding is that agent-RL papers naturally expose fields missing from completion RL: traces, external state, tool APIs, side effects, reward services, environment versions, and reset assumptions. RWML is especially relevant because it trains action-conditioned textual world models from sim-to-real gap rewards before task-success RL. The DPC does not deny this progress; it asks whether state, transition, cost, uncertainty, replay, and rollback claims are reported.

\paragraph{Sequence modeling, search, memory, and adaptation.}
Decision Transformer, Trajectory Transformer, Gato, Algorithm Distillation, ICPI, Reflexion, ReAct, Tree-of-Thoughts, Voyager, self-rewarding LMs, and SCoRe show that many LLM systems improve behavior through context, search, memory, trajectory modeling, or learned self-correction \citep{chen2021decisiontransformer,janner2021trajectory,reed2022gato,laskin2022algorithm,brooks2023icpi,shinn2023reflexion,yao2023react,yao2023tree,wang2023voyager,yuan2024selfrewarding,kumar2024score}. The reading pass found that these are not marginal cases. They are serious alternative explanations for apparent ``agentic learning.'' The DPC therefore includes an adaptation-surface field: what changes, over what horizon, under which feedback, with what privacy boundary, and whether a reward-driven policy/control update occurred.

\section{Blank Decision-Process Card Template}
\label{app:template}

Copy this card into the main paper or an appendix. Mark a field \emph{n/a} when it does not apply, and answer each remaining field in one to three sentences. Tags show the claim tiers for which Table~\ref{tab:dpc-tiers} lists the field as part of the minimum card: \textbf{[A]} response/preference alignment, \textbf{[V]} RL with verifiable rewards (which also carries the [A] fields), \textbf{[T]} tool/memory agent RL, \textbf{[D]} deployed/adaptive agent (which also carries the [T] fields), and \textbf{[S]} search, memory, or in-context adaptation without a reward-driven update. Fields tagged \emph{ext.} are extended fields to include when the claim depends on them. An omitted field caps the claim; it does not lower the paper's quality score.

\begin{description}\itemsep2pt
\item[1. Claim and tier \textnormal{[all]}] State the claim in one sentence, its tier, and the stage type from Table~\ref{tab:classes}. Name the strongest claim you are \emph{not} making.
\item[2. Policy and evaluation scope \textnormal{[all]}] Which policy, controller, or decision rule changed? On which evaluation or deployment distribution is the improvement claimed?
\item[3. State or belief \textnormal{[all; T, D: full trace]}] Prompt and prefix only, or observation history, external state, memory, hidden user or task variables? For agents, give the observation trace and what approximates the history or belief.
\item[4. Action granularity and horizon \textnormal{[all]}] Token, response, tool call, plan, memory write, or termination? Is the objective terminal, finite-horizon discounted, or otherwise limited? Say whether any option or hierarchy claim is made.
\item[5. Reward, preference, verifier, or cost \textnormal{[A, V, T, D]}] Source and the construct it targets. For preference data, give provenance; for a verifier, give its definition, false-positive and false-negative risks, and reward normalization \textnormal{[V]}; for agents, give reward and cost sources \textnormal{[T]}. If an LLM judge is used, give its family, prompt or rubric, calibration or disagreement checks, and any shared training data or lineage with the policy.
\item[6. Data provenance and reference policy \textnormal{[A, V]}] Behavior or preference data source, reference policy, filtering, annotator or judge process.
\item[7. Prompt/task support \textnormal{[A, V, T, D, S]}] Prompt or task distribution, strata, user or domain coverage, and the online query process if there is one.
\item[8. Response/trajectory support \textnormal{[A, V, T, D, S]}] Logged rejected alternatives, base-policy pass@$k$ or likelihood reachability \textnormal{[V]}, trajectory and tool-state coverage \textnormal{[T]}, unsupported-action flags, reward-model extrapolation caveats.
\item[9. RLVR dynamics \textnormal{[V]}] Entropy and length dynamics, domain coverage, and any reward-hacking or verifier-failure cases observed.
\item[10. Environment and side effects \textnormal{[T, D]}] Tool and action schema, environment version, reset and replay assumptions, off-policy trace reuse, side effects, cumulative costs.
\item[11. Search or memory mechanism \textnormal{[S]}] Search operator or context-update rule, evaluator used inside the loop, memory contents and lifetime, and an explicit statement that no reward-driven weight update occurred.
\item[12. Value and uncertainty \textnormal{[ext.]}] Critic or baseline target, process or value model, reward or verifier uncertainty, calibration check, and what uncertainty drives sampling, queries, or abstention.
\item[13. Model interface \textnormal{[ext., T]}] Transition, observation, reward, or cost model; planning operator; rollout limits; model-bias or sim-to-real check. Write \emph{n/a} for pure search over text.
\item[14. Constraint semantics \textnormal{[T, D]}] Expected cost, tail risk, chance or pathwise rule, state-conditional monitor, hard shield, or benchmark proxy; where the cost model was validated.
\item[15. Adaptation surface \textnormal{[all; D: full]}] What can change: context, memory, tool state, reward or judge model, adapters or weights. For persistent updates: update surface, privacy boundary, drift monitoring, evidence threshold, rollback trigger and target, and cumulative constraint budget.
\item[16. Overreads blocked \textnormal{[all]}] List the stronger readings of the result (for example exploration, online control, safe adaptation, broad reasoning) that the missing or n/a fields do not support.
\end{description}

\section{DPC Field Semantics}
\label{app:field-semantics}

The formal tuple $\mathsf{DPC}=(\mathsf{tier},\mathcal{O},\mathcal{H},\mathcal{B},\mathcal{A},\Pi,\mathcal{D}_{\mathrm{data}},R,\mathcal{C},\mathcal{U},\mathcal{M},\mathcal{E},\mathcal{U}_{\mathrm{adapt}})$ is defined in Section~\ref{sec:dpc}, together with its mapping to the fields of Table~\ref{tab:dpc} and the minimum and extended fields per claim tier in Table~\ref{tab:dpc-tiers}. This appendix gives the semantics of each field; Appendix~\ref{app:template} gives a blank card.

\paragraph{State or belief.}
For completion RL, state can often be represented as prompt plus generated prefix. For agents, the state is usually hidden: user intent, file contents, browser state, API state, memory, stale observations, and latent constraints are not all visible in the prompt. A DPC should therefore state whether the method assumes an MDP state, a POMDP history, a learned belief, or a pragmatic trace schema \citep{kaelbling1998pomdp}.

\paragraph{Action granularity and horizon.}
The action may be a token, response, reasoning step, tool call, code edit, memory write, subgoal, or termination decision. The discount factor and horizon are not actions, but they define the return timescale attached to those actions. A DPC should report whether the objective is terminal, finite-horizon discounted, average-reward, or otherwise horizon-limited. Tool calls and plans are often options in the informal sense, but an options claim requires initiation, internal policy, termination, and option-level value semantics \citep{sutton1999options,bacon2017optioncritic}. A DPC should prevent token-level optimization from being overread as hierarchical control.

\paragraph{Reward and measurement.}
Human preference labels, AI feedback, reward models, LLM judges, verifiers, process rewards, learned cost models, and environment success signals are measurement instruments. They should be reported with the construct they target, the population or task family they cover, error modes, calibration or disagreement checks, and overoptimization tests where possible \citep{gao2023overoptimization,eisenstein2023helping,casper2023open}. If an LLM judge supplies labels, rewards, or evaluations, the DPC should report whether the judge is the same model, family, or training source as the policy being optimized, because self-preference and shared blind spots can bias the measured improvement.

\paragraph{Prompt/task and response/trajectory support.}
For fixed-data or mixed-data methods, support is not optional. The card should split support into prompt/task support and response/trajectory support. Prompt/task support covers behavior-policy provenance, task strata, user or domain coverage, and the online query process if one exists. Response/trajectory support covers logged rejected alternatives, base-policy likelihood or pass@k reachability, tool-state reachability, unsupported-action flags, and reward-model extrapolation risk. Exact support over strings is impossible; approximate diagnostics are still better than silent extrapolation.

\paragraph{Value and uncertainty.}
A value object may be a PPO critic, a group baseline, a process verifier, a learned state value, a Q-like trajectory scorer, a generative critic, an ensemble, or a distributional estimate. The DPC should state its target: expected reward, success probability, cost, return distribution, advantage, or uncertainty. If the value guides exploration or safety, calibration and shift tests matter.

\paragraph{Model interface.}
Search over thoughts is not automatically model-based RL. A model-based claim should report what is modeled: transition, observation, reward, cost, user behavior, verifier reliability, or tool dynamics. It should also report rollout horizon, model uncertainty, model-bias checks, and whether imagined rollouts affect policy updates \citep{sutton1990dyna,chua2018pets,janner2019mbpo,schrittwieser2020muzero,hafner2023dreamerv3}.

\paragraph{Adaptation surface.}
LLMs adapt through context, scratchpads, retrieval memory, skill libraries, reward or judge models, adapters, weights, tool policies, and deployment rules. A DPC should distinguish conditioning from policy improvement and memory mutation from weight mutation. For any persistent update, it should report evidence thresholds, privacy boundaries, drift checks, evaluation distribution, rollback trigger, rollback target, and cumulative constraint budget. A checkpoint rollback does not erase a deployed memory write, and deleting a memory entry does not undo a weight update.

\section{Core RL concept evolution behind the DPC}
\label{app:core-evolution}

The DPC fields were not chosen as a generic checklist. They come from failure modes that mature RL repeatedly had to solve. Figure~\ref{fig:core-dpc-bridge} summarizes the bridge from core RL lessons to DPC fields, and Table~\ref{tab:core-lessons} spells out the specific reporting implication for each lesson.

\begin{figure}[t]
\centering
\setlength{\tabcolsep}{4pt}
\renewcommand{\arraystretch}{1.12}
\begin{tabular}{@{}c c c@{}}
\dpcboxgoldw{Mature RL lesson}{0.42cm}{0.28\linewidth} &
\dpcboxbluew{DPC field}{0.42cm}{0.25\linewidth} &
\dpcboxgreenw{LLM regime}{0.42cm}{0.28\linewidth} \\
\dpcboxgoldw{POMDPs:\\hidden state needs belief}{0.56cm}{0.28\linewidth} &
\dpcboxbluew{state / belief}{0.56cm}{0.25\linewidth} &
\dpcboxgreenw{tool and memory agents}{0.56cm}{0.28\linewidth} \\
\dpcboxgoldw{Offline RL:\\support controls extrapolation}{0.56cm}{0.28\linewidth} &
\dpcboxbluew{data support}{0.56cm}{0.25\linewidth} &
\dpcboxgreenw{RLHF / preference alignment}{0.56cm}{0.28\linewidth} \\
\dpcboxgoldw{Reward shaping:\\dense credit can change optima}{0.56cm}{0.28\linewidth} &
\dpcboxbluew{reward, cost, value}{0.56cm}{0.25\linewidth} &
\dpcboxgreenw{RLVR and process rewards}{0.56cm}{0.28\linewidth} \\
\dpcboxgoldw{CMDPs:\\costs are not scalar preferences}{0.56cm}{0.28\linewidth} &
\dpcboxbluew{constraint semantics}{0.56cm}{0.25\linewidth} &
\dpcboxgreenw{safe alignment and agents}{0.56cm}{0.28\linewidth} \\
\dpcboxgoldw{Model-based RL:\\models need bias checks}{0.56cm}{0.28\linewidth} &
\dpcboxbluew{model interface}{0.56cm}{0.25\linewidth} &
\dpcboxgreenw{world-model and tool agents}{0.56cm}{0.28\linewidth} \\
\dpcboxgoldw{Meta-RL:\\adaptation is an optimized surface}{0.56cm}{0.28\linewidth} &
\dpcboxbluew{adaptation surface}{0.56cm}{0.25\linewidth} &
\dpcboxgreenw{continual and test-time adaptation}{0.56cm}{0.28\linewidth}
\end{tabular}

\caption{Core RL lessons motivate DPC fields, which in turn bound language-model RL claims.}
\label{fig:core-dpc-bridge}
\end{figure}

\begin{table}[t]
\centering
\small
\resizebox{\linewidth}{!}{
\begin{tabular}{p{0.18\linewidth}p{0.35\linewidth}p{0.35\linewidth}}
\toprule
Core RL concept & Why the concept evolved & DPC implication for LLM systems \\
\midrule
POMDPs and belief states & Real agents often act with hidden state and stale observations \citep{kaelbling1998pomdp} & Tool/user agents should report histories, beliefs, external state, and hidden variables \\
Policy gradients and KL control & High-variance policy updates need baselines and distribution-shift controls \citep{williams1992reinforce,sutton1999policy,peters2010reps,schulman2015trpo,schulman2017ppo} & RLHF/RLVR papers should report update distribution, reference policy, KL/clip choices, and advantage construction \\
Preference feedback and dueling comparisons & Human or AI comparisons are noisy data from a query process, not direct utilities \citep{yue2009dueling,wirth2017preference,christiano2017deep} & Preference-optimization papers should report comparison provenance, online query policy, disagreement, and reward-model validity \\
Values and distributional RL & Long-horizon control needs reusable predictions and risk-sensitive estimates \citep{sutton1988td,watkins1992q,mnih2015human,mnih2016a3c,bellemare2017distributional,dabney2018distributional} & Process/value papers should report target return, calibration, policy dependence, and uncertainty \\
Reward shaping & Dense rewards can accelerate learning but can also alter the objective \citep{ng1999shaping} & Process rewards should state whether they are shaping, value prediction, curriculum, or objective modification \\
Offline RL support & Fixed-data improvement fails under unsupported actions and extrapolated values \citep{fujimoto2019bcq,kumar2020cql,kostrikov2021iql,yu2020mopo} & DPO/RLVR/trace-reuse papers should report behavior support and conservative/OPE caveats \\
Safe RL and CMDPs & Safety costs need separate channels and sometimes constraints during learning \citep{altman1999constrained,achiam2017cpo} & Alignment papers should report expected, tail, pathwise, or monitor-based constraint semantics \\
Exploration and intrinsic motivation & Random action diversity is not the same as information acquisition \citep{osband2016rlsvi,osband2016bootstrapped,pathak2017curiosity,burda2018rnd,eysenbach2018diayn} & RLVR/agent papers should report what uncertainty drives sampling, tool calls, human queries, or abstention \\
Model-based RL & Learned models improve sample efficiency but introduce model bias \citep{sutton1990dyna,chua2018pets,janner2019mbpo,schrittwieser2020muzero,hafner2023dreamerv3} & Agent papers should report transition/reward/cost models, rollout limits, and model-bias diagnostics \\
Options and hierarchy & Long tasks often need temporally extended actions with initiation and termination semantics \citep{sutton1999options,bacon2017optioncritic} & Tool calls, plans, retrieval episodes, and code edits should report whether they are primitive actions, macros, or learned options \\
Meta-RL & Adaptation needs an objective, task distribution, and state of learning \citep{duan2016rl2,finn2017maml,rakelly2019pearl} & In-context and continual systems should report update surface, horizon, and rollback \\
\bottomrule
\end{tabular}}
\caption{Core RL lessons that motivate DPC fields. The transferable object is not a single algorithm; it is the habit of making the decision process explicit.}
\label{tab:core-lessons}
\end{table}

\paragraph{How the core RL lessons shaped the DPC.}
The core RL literature is not used to argue that language systems should copy old algorithms unchanged. It shapes which questions the manuscript asks. POMDP work made ``prompt equals state'' too weak for tool and user agents, because hidden files, browser state, user intent, stale observations, and memory contents can determine whether an action is safe or useful. Policy-gradient and trust-region work made the optimizer label insufficient: a paper should say which distribution generated the samples, what baseline or critic reduced variance, how the reference policy or clipping controlled drift, and whether the update was on-policy, off-policy, or mixed. Preference-based RL and dueling-bandit work reframed fixed comparison data as a data-collection process with support, noise, and query-policy assumptions, not only as a supervised dataset.

Values, reward shaping, and distributional RL changed the treatment of process rewards. A process reward can be a value target, an advantage proxy, a heuristic curriculum, a potential-based shaping term, or a new objective. Those cases have different implications: potential-based shaping can preserve optimal policies under specific assumptions, while learned step rewards may change which reasoning traces are favored. Offline RL changed the support question from a vague data-quality issue into a policy-improvement issue: if an updated language policy puts probability on reasoning traces, tool states, or response styles absent from the behavior data, the improvement claim needs a conservative or diagnostic caveat.

Safe RL, model-based RL, options, and meta-RL changed the agent side of the paper. CMDPs separate rewards from costs, but expected-cost constraints are not enough for every user-specific or irreversible harm. Model-based RL shows that planning gains require transition, observation, reward, or cost models whose bias and uncertainty are checked. Options clarify why tool calls, retrieval sessions, proof attempts, and code edits should not be flattened into indistinguishable tokens when the claim depends on temporal abstraction. Meta-RL makes adaptation a variable with an objective, task distribution, evidence threshold, and rollback path rather than an informal appeal to context.

\section{Formal Interfaces: From Contextual Bandit to Language-Agent POMDP/CMDP}
\label{app:formal-interfaces}

\subsection{Contextual-bandit reduction}
\label{app:bandit}

For fixed-prompt response optimization, the contextual bandit has contexts $x\sim \mathcal{D}$, action space $\mathcal{Y}$ of complete responses, policy $\pi_\theta(y\mid x)$, reward $R(x,y)$, and reference policy $\pi_{\mathrm{ref}}$, with the KL-regularized objective of Eq.~\eqref{eq:klrlhf}. Section~\ref{sec:formal} states the five conditions under which the token-level process reduces to this bandit. The reduction fails whenever one of those conditions is violated, and each failure calls for additional DPC fields:
\begin{itemize}\itemsep0pt
\item \emph{External effects inside the episode} (tool calls, user interactions, retrieval or memory writes that change later observations; condition 3 and 5): report the observation trace, external state, and side effects.
\item \emph{Process rewards claimed as causal credit} (not merely variance reduction or curriculum; condition 3): report what the process signal estimates and how it is calibrated to terminal reward.
\item \emph{Online data from an evolving environment, or updates inside the interaction episode} (conditions 1 and 4): report the data-generating process, replay, and reset assumptions.
\item \emph{Cumulative or path-dependent safety costs} (condition 3): report the constraint semantics rather than a per-response score.
\end{itemize}
In these cases the DPC should expose the underlying POMDP, CMDP, or offline-to-online process instead of relying on response-level notation.

\subsection{Language-agent POMDP/CMDP interface}
\label{app:agent-interface}

For a language agent, observations $o_t$ can include user messages, tool outputs, files, retrieved documents, environment screens, reward feedback, and monitor signals. A trace can be written as
\[
h_t=(o_0,a_0,r_0,c_0,\ldots,o_{t-1},a_{t-1},r_{t-1},c_{t-1},o_t),
\]
where $c_t\in\mathbb{R}^m$ records cost channels such as privacy exposure, resource use, policy violations, or irreversible side effects. A belief-state policy can be written
\[
b_t = \eta_\psi(h_t), \qquad a_t\sim \pi_\theta(\cdot\mid b_t),
\]
with transition and observation kernels hidden or learned:
\[
s_{t+1}\sim P(\cdot\mid s_t,a_t), \qquad o_{t+1}\sim O(\cdot\mid s_{t+1},a_t).
\]
The reporting implication is simple. If a paper claims long-horizon agentic control, it should identify the trace variables that approximate $h_t$ or $b_t$, not only the prompt template. If it claims safety, it should specify whether costs are evaluated per response, per step, per episode, or across the deployed lifetime.

A constrained language-agent objective can be written schematically as
\[
\max_\pi \; \mathbb{E}_\pi\!\left[\sum_{t=0}^{H-1}\gamma^t r_t\right]
\quad \text{s.t.}\quad
\mathbb{E}_\pi\!\left[\sum_{t=0}^{H-1}\gamma^t c_{i,t}\right]\le d_i.
\]
This expected-cost form is not enough for every safety claim. If the harm is irreversible or user-specific, a DPC should state whether the claim is expected-cost, tail-risk, chance-constraint, pathwise, temporal-rule, state-conditional monitor, or hard-shield based.
If the cost channel itself is learned from preference data, synthetic labels, an LLM judge, or a verifier, it should be reported like a reward model: data provenance, construct target, calibration, disagreement, shift, and overoptimization risk. Otherwise a paper can appear to report a constraint while only moving the unverified proxy from the reward column to the cost column.

\section{Equation and definition checks}
\label{app:mathchecks}

\paragraph{MDP and policy gradient.}
The standard finite-horizon MDP objective is
\begin{equation}
J(\theta)=
\mathbb{E}_{\tau\sim p^\pi_\theta}\left[\sum_{t=0}^{H-1}\gamma^t r(s_t,a_t)\right],
\quad
p^\pi_\theta(\tau)=\rho_0(s_0)\prod_{t=0}^{H-1}\pi_\theta(a_t\mid s_t)P(s_{t+1}\mid s_t,a_t).
\label{eq:mdp}
\end{equation}
With an advantage estimator $\hat A_t$, a schematic score-function policy-gradient estimator is
\begin{equation}
\nabla_\theta J(\theta)
\approx
\mathbb{E}_{\tau\sim p^\pi_\theta}\left[
\sum_{t=0}^{H-1}\nabla_\theta\log \pi_\theta(a_t\mid s_t)\hat A_t
\right].
\label{eq:pg}
\end{equation}
Eq.~\eqref{eq:mdp} is the standard finite-horizon discounted expected-return objective. Eq.~\eqref{eq:pg} is a schematic score-function estimator with an advantage estimate. In a full derivation, the trajectory law includes the transition kernel and the advantage may be $Q^\pi(s,a)-V^\pi(s)$, return minus baseline, or a bootstrapped estimate \citep{williams1992reinforce,sutton1999policy,schulman2017ppo}. These equations define the policy-improvement background behind the DPC; they do not claim a specific estimator for every LLM method.

\paragraph{KL-regularized RLHF, PPO, and REPS/TRPO lineage.}
Eq.~\eqref{eq:klrlhf} is the sequence-level or response-level form of the KL-regularized reward objective used in early LM RLHF and InstructGPT-style pipelines \citep{ziegler2019fine,stiennon2020learning,ouyang2022training}. The sequence log-ratio factorizes into token log-ratios under autoregressive factorization, but EOS and length handling affect the effective penalty. PPO approximates conservative policy improvement through clipped ratios rather than enforcing a hard trust-region constraint:
\begin{equation}
L^{\mathrm{PPO}}(\theta)=
\mathbb{E}_t\left[
\min\left(\rho_t(\theta)\hat A_t,\;
\mathrm{clip}(\rho_t(\theta),1-\epsilon,1+\epsilon)\hat A_t\right)
\right],
\quad
\rho_t(\theta)=\frac{\pi_\theta(a_t\mid s_t)}{\pi_{\theta_{\mathrm{old}}}(a_t\mid s_t)}.
\label{eq:ppo}
\end{equation}
Eq.~\eqref{eq:ppo} is the clipped PPO surrogate. PPO encourages conservative updates; it does not enforce the hard constrained update of TRPO or the trajectory-distribution relative-entropy constraint of REPS \citep{peters2010reps,schulman2015trpo,schulman2017ppo}.

\paragraph{DPO and preference assumptions.}
Reward models are often fit with a Bradley-Terry likelihood,
\begin{equation}
P_\phi(y_w\succ y_l\mid x)
=\sigma\left(r_\phi(x,y_w)-r_\phi(x,y_l)\right).
\label{eq:bt}
\end{equation}
For a KL-regularized objective, DPO uses the fact that an optimal reward can be represented as
\begin{equation}
r^*(x,y)=
\beta \log \frac{\pi^*(y\mid x)}{\pi_{\mathrm{ref}}(y\mid x)}+\beta\log Z(x),
\label{eq:dpo-reward}
\end{equation}
so the prompt-dependent partition term cancels in pairwise differences. The standard DPO loss is
\begin{equation}
\mathcal{L}_{\mathrm{DPO}}(\theta)=
-\mathbb{E}_{(x,y_w,y_l)}
\log \sigma\left(
\beta\log\frac{\pi_\theta(y_w\mid x)}{\pi_{\mathrm{ref}}(y_w\mid x)}
-\beta\log\frac{\pi_\theta(y_l\mid x)}{\pi_{\mathrm{ref}}(y_l\mid x)}
\right).
\label{eq:dpo}
\end{equation}
Eq.~\eqref{eq:bt} is the Bradley-Terry pairwise reward likelihood. Eq.~\eqref{eq:dpo-reward} and Eq.~\eqref{eq:dpo} follow the DPO derivation under a KL-regularized objective and pairwise preference model; the partition function cancels in pairwise differences \citep{rafailov2023dpo}. The usual DPO training loop is fixed-data supervised preference fitting, so its DPC should report data provenance and support rather than claiming online exploration.

\paragraph{Offline support.}
The occupancy notation in the main text is a conceptual bridge from offline RL. A standard sufficient condition for exact off-policy improvement arguments is that the target policy does not put probability mass on state-action regions absent from the behavior distribution. In approximate deep RL, the issue appears as extrapolation error and motivates support constraints, pessimism, expectile-style extraction, or uncertainty penalties \citep{fujimoto2019bcq,kumar2020cql,kostrikov2021iql,yu2020mopo}. Exact support over natural-language strings is not enumerable; the reportable objects are approximations such as behavior-policy provenance, base-policy likelihood/pass@k strata, task coverage, logged rejected alternatives, trajectory/tool-state reachability, reward-model extrapolation flags, and conservative/OPE caveats. $\chi$PO shows a direct LLM preference-optimization import of pessimism \citep{huang2024xpo}.

\paragraph{CMDPs and stronger safety semantics.}
CMDPs separate reward from expected cumulative costs,
\begin{equation}
\begin{aligned}
&\max_\pi J_R(\pi)
\quad \mathrm{s.t.}\quad
J_{C_i}(\pi)\le d_i,\; \lambda_i\ge 0,\; i=1,\dots,m,\\
&\mathcal{L}(\pi,\lambda)=
J_R(\pi)-\sum_i\lambda_i\big(J_{C_i}(\pi)-d_i\big).
\end{aligned}
\label{eq:cmdp}
\end{equation}
Eq.~\eqref{eq:cmdp} gives expected cumulative cost constraints. This is sufficient for some Safe RLHF formulations but not for all LLM-agent safety claims. Tail risk, chance constraints, temporal/pathwise rules, state-conditional monitors, and hard shields may be necessary when violations are irreversible or user-specific. The main text therefore asks papers to report the semantics of the constraint, not merely a scalar harmlessness reward.

\paragraph{GRPO.}
In RL with verifiable rewards the reward source is often cheaper and less subjective than a learned preference reward, but that does not remove decision-process assumptions. Let a prompt $x$ produce a group $\{y_i\}_{i=1}^G$ from an old policy, with verifier rewards $r_i$ and group-normalized advantage
\[
\hat A_i = \frac{r_i-\mathrm{mean}_j(r_j)}{\mathrm{std}_j(r_j)+\epsilon}.
\]
A schematic GRPO-style clipped objective can be written as
\[
\begin{aligned}
\mathcal{L}_{\mathrm{grp}}(\theta)
=-\mathbb{E}_{x,\{y_i\}}\Bigg[
&\frac{1}{G}\sum_{i=1}^G
\min\!\left(\rho_i(\theta)\hat A_i,\,
\mathrm{clip}(\rho_i(\theta),1-\epsilon_c,1+\epsilon_c)\hat A_i\right)\\
&-\beta\,\widehat{D}_{\mathrm{KL}}
\Bigg].
\end{aligned}
\]
Here $\rho_i$ denotes the sampled-sequence or token-level policy ratio, and $\widehat{D}_{\mathrm{KL}}$ the implementation's sampled KL estimate against a reference policy. DeepSeekMath-style GRPO samples groups from an old policy and uses group-relative sequence advantages; DAPO-style systems modify sampling filters, token/sequence normalization, masking, clipping variants, KL estimators, length handling, entropy treatment, and stability details \citep{shao2024deepseekmath,yu2025dapo}. The equation is a family-level abstraction, not a claim that every RLVR system uses identical details. Those details affect the claim, so a result should report verifier coverage, verifier false positives, base-policy reachability, reward normalization, length effects, entropy collapse, and domain transfer rather than relying only on the optimizer name.

\paragraph{Reward shaping and process rewards.}
Potential-based shaping adds $F(s,a,s')=\gamma\Phi(s')-\Phi(s)$ and preserves optimal policies under standard assumptions \citep{ng1999shaping}. The discounted shaping return telescopes:
\[
\sum_{t=0}^{H-1}\gamma^t F(s_t,a_t,s_{t+1})
=\gamma^H\Phi(s_H)-\Phi(s_0).
\]
Most LLM process rewards are learned, heuristic, or verifier-derived rather than proven potential functions. The DPC therefore distinguishes policy-invariant shaping, calibrated value prediction, heuristic curriculum, and intentional objective modification.

\paragraph{Meta-RL and context adaptation.}
RL$^2$, MAML, and PEARL instantiate different adaptation mechanisms: recurrent history-state adaptation, gradient-based weight adaptation, and latent task inference \citep{duan2016rl2,finn2017maml,rakelly2019pearl}. Algorithm Distillation is supervised sequence modeling over RL-generated histories; ICPI is in-context policy iteration without weight-level RL \citep{laskin2022algorithm,brooks2023icpi}. A DPC for adaptation should state which variable changes and how the update is evaluated.

\section{Method Families, Boundary Cases, and Representative Audits}
\label{app:methods}

This section merges three views of the same literature: a comparison of method families by the object they optimize, the boundary cases that motivated the conservative classification rule, and the representative-paper audit behind the main-text claim ceilings.

\subsection{Objective-level comparison}
\label{app:objective-comparison}

Table~\ref{tab:objective-comparison} compares method families by the object optimized or modeled, rather than by a broad RL label. The table supports review triage: a family can be technically strong while still supporting only a narrower claim.

\begin{table}[t]
\centering
\small
\resizebox{\linewidth}{!}{
\begin{tabular}{p{0.15\linewidth}p{0.24\linewidth}p{0.25\linewidth}p{0.28\linewidth}}
\toprule
Family & Objective-level object & What the reading pass verified & DPC caveat \\
\midrule
PPO-RLHF & Policy-gradient optimization of learned preference reward with KL/reference control & Reward-driven policy optimization at the RLHF stage; reward model and KL are central \citep{ziegler2019fine,stiennon2020learning,ouyang2022training} & Proxy reward validity and support determine alignment claim strength \\
DPO family & Fixed-data preference classification derived from KL-regularized preference RL & Avoids explicit RL loop while optimizing policy/reference log-ratio preference loss \citep{rafailov2023dpo} & No online exploration unless new data are sampled by the trained policy \\
GRPO/RLVR & Group-relative policy-gradient updates from verifier rewards & Reward-driven policy optimization for sampled verifier rewards; often critic-free and sensitive to group baselines, length, entropy, and normalization \citep{shao2024deepseekmath,yu2025dapo} & Verifier gains need base-support and verifier-failure reporting \\
Process rewards & Intermediate scores, values, or advantages over reasoning steps & Active work exists; signals differ in whether they are PRMs, progress advantages, values, or shaped rewards \citep{lightman2023verify,wang2024mathshepherd,setlur2024rewarding} & Dense reward should not be assumed policy-invariant or calibrated \\
OREO/value RL & Maximum-entropy offline RL with policy/value consistency over reasoning trajectories & Explicitly trains value functions and uses soft Bellman-style consistency \citep{wang2024oreo} & Offline support and value calibration still need reporting \\
GenAC, HCAPO, RLVMR & Actor-critic, hindsight credit, or process/meta-reasoning advantages & Values and credit assignment are re-emerging, especially for reasoning and agents \citep{shan2026genac,tan2026hcapo,zhang2025rlvmr} & Critic reliability and hallucinated credit remain live risks \\
Safe RLHF & Reward/cost separation and constrained optimization & Safe/constrained alignment is active and not absent \citep{dai2023safe,moskovitz2023confronting,pandit2025certifiable} & Expected response costs do not imply pathwise deployed-agent safety \\
Agent Lightning/RWML & Trace-level agent RL and action-conditioned world-model learning & Agent RL has explicit states, actions, rewards, transitions, observability, and reward services \citep{luo2025agentlightning,wang2026rwml} & Deployment claims require environment versioning, costs, replay, uncertainty, and rollback \\
Decision and trajectory transformers & Sequence modeling over return-conditioned or state-action-reward trajectories & Strong offline control alternatives without online policy-gradient updates \citep{chen2021decisiontransformer,janner2021trajectory} & Report as trajectory modeling/planning unless reward-driven policy improvement occurs \\
Inference-time search and memory & Search, memory, reflection, tool use, or skill libraries at inference time & Useful decision processes that can improve behavior without RL weight updates \citep{shinn2023reflexion,yao2023react,yao2023tree,wang2023voyager} & Report adaptation surface and memory lifetime; do not imply reward-driven policy improvement by vocabulary alone \\
\bottomrule
\end{tabular}}
\caption{Objective-level distinctions that the DPC is designed to preserve.}
\label{tab:objective-comparison}
\end{table}

\subsection{Boundary cases and non-RL comparators}
\label{app:boundary}

Table~\ref{tab:boundary} gives the main boundary cases that motivated the conservative classification rule. The table keeps search, memory, and sequence-modeling methods from being flattened into either ``RL'' or ``not useful.''

\begin{table}[t]
\centering
\small
\resizebox{\linewidth}{!}{
\begin{tabular}{p{0.18\linewidth}p{0.29\linewidth}p{0.23\linewidth}p{0.24\linewidth}}
\toprule
Method or family & Mechanism & DPC label & Why the label matters \\
\midrule
STaR & Sample rationales, filter correct traces, fine-tune on successful examples \citep{zelikman2022star} & Reward-filtered self-training & Reward-like filtering is not policy-gradient or value learning \\
Quiet-STaR & Latent thought tokens receive reward from future-token prediction improvement \citep{zelikman2024quiet} & Reward-driven latent-thought training & The reward-driven update is central, but reward is predictive utility \\
Decision Transformer & Return-conditioned supervised sequence modeling on offline trajectories \citep{chen2021decisiontransformer} & Return-conditioned sequence modeling & Strong control results do not imply online policy improvement \\
Trajectory Transformer & Autoregressive trajectory modeling and planning \citep{janner2021trajectory} & Trajectory model/planner & Planning with a sequence model should report model/support assumptions \\
Algorithm Distillation & Transformer imitates histories generated by RL algorithms \citep{laskin2022algorithm} & Supervised distillation of RL histories & The learned context policy may adapt, but training is supervised \\
ICPI & LLM prompted to perform policy-iteration-like updates in context \citep{brooks2023icpi} & In-context policy-iteration analogue & Policy iteration is simulated in context, not necessarily weight-level RL \\
Reflexion & Verbal feedback written into memory for later trials \citep{shinn2023reflexion} & Memory/adaptation, not a reward-driven policy-improvement stage by itself & ``Verbal reinforcement'' should not be read as reward-driven policy update \\
ReAct and Tree-of-Thoughts & Reasoning/action traces and search over thoughts \citep{yao2023react,yao2023tree} & Search/planning boundary cases & Search operators, evaluators, and memory should be reported separately from RL \\
Voyager & Skill library and self-improvement in an embodied game environment \citep{wang2023voyager} & Memory/skill-library agent & Persistent memory improves behavior, but policy-update claims need separate evidence \\
Self-rewarding LMs & Model-generated judgments used for iterative improvement \citep{yuan2024selfrewarding} & Boundary case & Judge drift and feedback loops are central DPC fields \\
SCoRe & Multi-turn RL trains self-correction with shaped rewards \citep{kumar2024score} & Reward-driven self-correction training & Shows that self-correction can cross from prompting into policy optimization when reward-driven updates are present \\
\bottomrule
\end{tabular}}
\caption{Boundary cases. The DPC protects these methods by making their actual decision process legible without forcing them into an RL/non-RL binary.}
\label{tab:boundary}
\end{table}

\subsection{Representative paper audit}
\label{app:audit}

The main text includes a compact claim-ceiling table and a GRPO/RLVR card (Tables~\ref{tab:audit} and~\ref{tab:grpo-card}). The fuller audit asked three questions of each method family: what decision variable is changed, what feedback signal justifies the change, and what stronger claim would need additional DPC fields.

Table~\ref{tab:dpo-full-dpc} shows the field-by-field version for DPO. It is included because the review concern is operational: reviewers need to see how a card changes a claim, not only the abstract schema.

\begin{table}[t]
\centering
\small
\resizebox{\linewidth}{!}{
\begin{tabular}{p{0.18\linewidth}p{0.34\linewidth}p{0.38\linewidth}}
\toprule
DPC field & DPO example \citep{rafailov2023dpo} & Claim consequence \\
\midrule
Claim tier & Fixed-data preference optimization derived from a KL-regularized preference-RL objective & Supports preference-alignment claims under comparison-data assumptions, not online exploration or deployed control \\
State or belief & Prompt or dialogue context; no external environment state or learned belief state in the standard objective & Completion-level abstraction is appropriate unless the paper adds tools, users, or persistent state \\
Action granularity and horizon & Whole response or pairwise response alternatives; terminal preference comparison; no within-episode discount convention is central & Temporal credit and option claims are not supported by the standard response-level loss \\
Reward and cost & Pairwise preference data induces an implicit reward/log-ratio relation; any GPT-style judge used for evaluation should be reported separately from the trained policy & Reward validity depends on preference provenance, judge rubric, and judge-policy relation; no safety-cost constraint follows automatically \\
Prompt/task support & Prompts come from the preference dataset and evaluation sets reported by the paper & Broad prompt coverage cannot be assumed outside the reported domains \\
Response/trajectory support & Support comes from logged preferred and rejected responses and the reference/base-policy likelihood region & The method should not be read as discovering unsupported actions without additional online data or conservative diagnostics \\
Value and uncertainty & No learned critic is used in the standard DPO objective; uncertainty enters through preference noise, judge disagreement, and dataset coverage & Value-learning or calibrated-risk claims require extra evidence \\
Model interface & No transition, observation, reward, or cost model for an external environment is learned & Model-based control and tool-state claims are out of scope \\
Adaptation surface & Persistent update to policy weights; no external memory write, tool policy, or deployment-time update surface is part of the standard objective & Checkpoint rollback differs from memory deletion or tool-state rollback \\
Policy and evaluation scope & Policy $\pi_\theta$ initialized from the reference model; evaluation on the held-out prompts and judge-based win rates the paper reports & The gain is claimed only for that policy, those prompts, and that judge; it does not transfer by default to other domains or evaluators \\
Strongest claim ceiling & A policy was fit to prefer dataset-winning responses under a regularized preference objective & Exploration, online control, safe adaptation, and deployed-agent claims need additional DPC fields \\
\bottomrule
\end{tabular}}
\caption{A field-by-field DPC for DPO. The entry is not a criticism of DPO; it shows how the card preserves the strongest supported claim while blocking stronger inferences.}
\label{tab:dpo-full-dpc}
\end{table}

\paragraph{PPO-RLHF, RLAIF, and assistant post-training.}
Ziegler-style LM preference tuning, summarization from human feedback, InstructGPT, helpful/harmless assistants, Sparrow, Constitutional AI/RLAIF, Llama 2, and Tulu 3 all support the claim that response-level preference optimization is a mature language-model RL regime \citep{ziegler2019fine,stiennon2020learning,ouyang2022training,bai2022helpful,glaese2022sparrow,bai2022constitutional,lee2024rlaif,touvron2023llama2,lambert2024tulu3}. The decision variable is the conditional language policy, the feedback signal is a learned human or AI preference reward, and the update is usually KL-regularized policy optimization or a pipeline containing such a stage. Because the policy samples a whole response and a learned reward model or AI-feedback model scores it, this stage is often a contextual bandit over complete responses even though the policy is autoregressive at the token level (Section~\ref{sec:formal}); the reading pass verified it as genuine reward-driven policy optimization. The DPC caveat is measurement validity: preference-label population, reward-model calibration, judge drift, reward overoptimization, and support under prompt distribution shift determine how far the result can be read as alignment rather than proxy-reward improvement.

\paragraph{DPO, IPO, KTO, SLiC-HF, RRHF, ORPO, SimPO, and $\chi$PO.}
The reading pass found that direct preference methods should not be dismissed as nontechnical substitutes for RLHF. They encode regularized preference-learning structure, stabilize training, and often matter more in practical post-training recipes than online PPO. Their common training loop, however, is fixed-data optimization over preference or ranking examples \citep{rafailov2023dpo,azar2023general,ethayarajh2024kto,zhao2023slic,yuan2023rrhf,hong2024orpo,meng2024simpo}. This makes them strong evidence for fixed-data preference alignment, especially when the comparison data are high quality, but not evidence for exploration, online control, or safe adaptation unless the paper adds and reports an online query process. The DPC should therefore record the comparison data source, reference policy, rejected alternatives, filtering, annotator or judge process, and support limitations. $\chi$PO and online preference work narrow the support gap, so the remaining requirement is not ``invent offline preference RL''; it is to report behavior support, pessimism, online query policy, and extrapolation risk when those claims are made \citep{huang2024xpo,calandriello2024online}.

\paragraph{GRPO, DAPO, DeepSeek-R1, Kimi k1.5, ProRL, Tulu 3, and iGRPO.}
RLVR methods show that language-model RL can scale when rewards are cheap, dense enough, and objectively checked. The decision variable is again a policy over sampled reasoning traces or answers, but the reward comes from a verifier rather than a learned preference model \citep{shao2024deepseekmath,deepseekai2025r1,yu2025dapo,kimi2025k15,liu2025prorl,lambert2024tulu3,hatamizadeh2026igrpo}. A cheaper, less subjective reward does not remove decision-process assumptions; the group-relative objective is given in Appendix~\ref{app:mathchecks}. The reading pass also found that mechanism studies make the result more conditional than a short summary suggests: base-policy pass@k support, entropy and length dynamics, reward normalization, sampling filters, verifier coverage, and false positives can dominate the interpretation. The DPC should make those objects visible before a paper claims broad reasoning capacity.

\paragraph{Process rewards, value models, and credit assignment.}
PRM800K, Math-Shepherd, Rewarding Progress, PROGRS, OREO, GenAC, HCAPO, RLVMR, and intrinsic credit-assignment work weakened any blanket claim that language-model RL lacks values or temporal credit \citep{lightman2023verify,wang2024mathshepherd,setlur2024rewarding,rezaei2026progrs,wang2024oreo,shan2026genac,tan2026hcapo,zhang2025rlvmr,auzina2026intrinsic}. The remaining issue is semantic precision. A PRM estimates step correctness or preference; a progress model estimates whether a state has moved closer to success; a value model estimates future return; a hindsight-credit method reallocates final reward to earlier decisions; a generative critic may score or produce critiques; and any of them may amount to a changed objective. A DPC should state the target, whether the estimator is policy-dependent, how it is calibrated to terminal reward and costs, and whether any shaping claim satisfies a policy-invariance argument or is only an empirical heuristic.

\paragraph{Safe RLHF and constrained alignment.}
Safe RLHF, constrained overoptimization, natural-language constraints, UC-MOA, certifiable Safe RLHF, primal-dual Safe RLHF, and optimistic primal-dual safe alignment show that constrained alignment is an active line, not an absent one \citep{dai2023safe,moskovitz2023confronting,chua2025constraints,cheng2025ucmoa,pandit2025certifiable,liu2026safeprimaldual,li2026opdsafealignment}. The DPC caveat is scope. A response-level expected cost, scalar harmlessness reward, or benchmark cost model does not automatically cover user-specific temporal rules, cumulative privacy exposure, irreversible tool effects, chance constraints, pathwise prohibitions, or learning-time violations. Papers should report which constraint semantics they claim and which cost model validates them.

\paragraph{WebGPT, WebShop, AgentGym-RL, Agent Lightning, LOOP, RWML, SimpleTIR, AutoTIR, and tool RL.}
Agent and tool-use papers made the DPC necessary because they expose decision-process objects that response RL can hide: observations, browser or API states, tool schemas, traces, transition-like records, reward services, environment versions, reset assumptions, and side effects \citep{nakano2021webgpt,yao2022webshop,xi2025agentgym,luo2025agentlightning,chen2025loop,wang2026rwml,xue2025simpletir,wei2025autotir,wu2026demystifying}. A trace-level agent method has observation histories, external state, tool schemas, transition-like records, reward services, cost channels, and reset assumptions, and a world-model method additionally inherits model-bias questions from Dyna, PETS, MBPO, MuZero, and Dreamer-style work \citep{sutton1990dyna,chua2018pets,janner2019mbpo,schrittwieser2020muzero,hafner2023dreamerv3}. The audit conclusion is not that agent RL is missing. It is that deployed-agent claims need stronger reporting than benchmark success: trace support, off-policy reuse, costs, rollback, model uncertainty, API nondeterminism, and model-bias checks when world models or simulators are used.

\paragraph{Decision Transformer, Algorithm Distillation, ICPI, ReAct, Tree-of-Thoughts, Reflexion, Voyager, self-rewarding LMs, and SCoRe.}
The sequence, search, memory, and adaptation cluster changed the taxonomy most. Decision Transformer and Trajectory Transformer show that return-conditioned sequence models and trajectory models can produce control-like behavior without online policy-gradient updates \citep{chen2021decisiontransformer,janner2021trajectory}. Algorithm Distillation and ICPI show that learning or prompting can internalize policy-improvement-like structure without a weight-level RL update at the stage under review \citep{laskin2022algorithm,brooks2023icpi}. ReAct, Tree-of-Thoughts, Reflexion, and Voyager improve inference through search, tool traces, verbal memory, or skill libraries \citep{yao2023react,yao2023tree,shinn2023reflexion,wang2023voyager}. SCoRe crosses the boundary when policy training is driven by self-correction rewards \citep{kumar2024score}. The DPC should report the adaptation surface: context, memory, search tree, skill library, reward model, adapter, or weights; the horizon over which it changes; and the privacy and rollback boundary.

\section{Duplicate-check map for retained DPC requirements}
\label{app:duplicate}

Table~\ref{tab:duplicate} records how retained requirements were narrowed after checking nearby work. The right reading is conservative: each row rejects an overbroad absence claim and keeps only the reporting requirement that remains.

\begin{table}[t]
\centering
\small
\resizebox{\linewidth}{!}{
\begin{tabular}{p{0.20\linewidth}p{0.37\linewidth}p{0.35\linewidth}}
\toprule
DPC requirement & Nearest prior work checked & Narrow surviving claim \\
\midrule
Credit assignment & PRM800K, Math-Shepherd, Rewarding Progress, OREO, GenAC, RLVMR, intrinsic credit assignment, HCAPO, PROGRS, Agent Lightning & Need auditable credit for open-ended tool, memory, user, and document tasks where intermediate credit may conflict with terminal utility \\
Epistemic exploration & DAPO, ProRL, Kimi k1.5, one-example RLVR, AgentGym-RL, intrinsic credit, exploration hacking & Sampling and curricula exist; calibrated uncertainty over verifiers, tools, users, rewards, and constraints is not routine \\
Offline support & DPO, IPO, Online IPO, OREO, RLPT, $\chi$PO, Echo Chamber, Yue et al. & Offline and hybrid methods exist; coverage, unsupported-action diagnostics, pessimism, and OPE are underreported \\
Model-based agents & ICPI, Tree-of-Thoughts, ReST-MCTS*, WebGPT, Agent Lightning, RWML, SimpleTIR, AutoTIR & Search and early world models exist; persistent transition/reward/cost/uncertainty models with bias controls are not standard \\
Constraints & Safe RLHF, constrained overoptimization, natural-language constraints, UC-MOA, certifiable Safe RLHF, primal-dual Safe RLHF, optimistic primal-dual alignment & Response-level and benchmark constraints exist; long-horizon state-conditional costs over histories remain underdeveloped \\
Adaptation & Algorithm Distillation, ICPI, Reflexion, Voyager, SCoRe, Agent Lightning, era-of-experience agenda & Adaptation exists; safe update surfaces, evidence thresholds, privacy, rollback, and reward-drift controls are not standardized \\
Values & PPO critics, PRMs, OREO, GenAC, HCAPO, Rewarding Progress, RLVMR & Value-like models exist; calibrated, policy-aware, shift-tested values for language/tool trajectories are not routine \\
\bottomrule
\end{tabular}}
\caption{Gap claims retained only after nearby work was checked. Broad claims such as ``LLM RL has no values'' or ``LLM agents lack planning'' were rejected.}
\label{tab:duplicate}
\end{table}

\paragraph{Credit assignment nuance.}
The closest papers solve relevant subproblems. The retained claim is not that process rewards are missing; it is that open-ended, non-verifiable, long-horizon tasks need evidence that intermediate credit preserves or predicts terminal utility and costs under the policy being trained.

\paragraph{Exploration nuance.}
DAPO, Kimi k1.5, ProRL, AgentGym-RL, intrinsic credit, and exploration-hacking analyses show real exploration work. The retained claim is narrower: most reporting still treats entropy, oversampling, curricula, or dynamic sampling as sufficient without identifying the epistemic uncertainty being reduced.

\paragraph{Offline support nuance.}
DPO-family methods, $\chi$PO, OREO, RLPT, Echo Chamber, Yue et al., and related analyses make support central. The retained claim is about routine diagnostics: behavior-policy provenance, unsupported reasoning/tool states, conservative improvement, and reward extrapolation reports.

\paragraph{Model-based nuance.}
Search, MCTS-like reasoning, ICPI, RWML, and Agent Lightning narrow the model-based gap. The residual issue is persistent, audited models of transition, observation, reward, cost, and uncertainty for language-agent environments, not the absence of planning.

\paragraph{Constraint nuance.}
Safe RLHF and newer constrained methods show that CMDP ideas have entered LLM alignment. The residual issue is constraint semantics for long-running agents: state-conditional rules, cumulative cost budgets, pathwise prohibitions, hard monitors, and adaptation-time violations.

\paragraph{Adaptation nuance.}
Algorithm Distillation, Reflexion, Voyager, SCoRe, ICPI, and Agent Lightning show adaptation and self-improvement. The remaining need is a safe adaptation interface: what changes, what evidence justifies the change, what user data are retained, and how the system rolls back.

\paragraph{Value nuance.}
The value-function gap was narrowed substantially. The retained requirement is calibrated, policy-aware value estimation for language/tool trajectories, including uncertainty and shift tests when values guide safety or exploration.

\section{Residual limitations}
\label{app:limitations}

Several cited 2025--2026 papers are arXiv preprints or technical reports. Their existence is relevant for duplicate checking, but their empirical claims should be treated as provisional until peer review and independent reproduction. Industrial systems such as DeepSeek-R1, Kimi k1.5, Llama 2, and Tulu 3 disclose useful but incomplete training details; this paper classifies only published stages. Finally, the DPC is a first standard, not a settled benchmark or proof system. It should be refined as long-horizon language-agent evaluations become less synthetic and as deployed adaptation evidence matures.

\clearpage
\section{Frequently Asked Questions}
\label{app:faq}

\paragraph{Q1. What is a Decision Process Card?}
A DPC is a short, tiered report attached to a paper's RL or agentic claim. It records the decision process the claim depends on: state or belief representation, action granularity and horizon, reward and cost source, prompt/task support, response/trajectory support, value or uncertainty object, model interface, adaptation surface, and policy and evaluation scope (Table~\ref{tab:dpc}). It does not require solving every RL problem; it requires exposing which parts of the decision process the paper actually studied.

\paragraph{Q2. What problem is the DPC trying to solve?}
``RL'' is currently used as a single label for very different decision processes in LLM post-training: fixed-data preference fitting, verifier reward optimization, tool-mediated agent training, and deployed adaptive control. Because reward gains are not self-interpreting, this ambiguity lets a paper's language imply stronger claims (exploration, control, safe adaptation) than its evidence supports. The DPC gives authors, reviewers, and readers a shared vocabulary for checking what was actually optimized, under which assumptions.

\paragraph{Q3. Is the paper arguing that current language model RL research is technically shallow?}
    No, the opposite. The literature audit (Section~\ref{sec:evidence} and Appendix~\ref{app:reading-pass}) finds real technical depth in several regimes: KL-regularized RLHF, RLVR, process/value methods, constrained alignment, and agent RL. The position is that maturity is uneven and inconsistently reported across regimes, not that the field lacks substance.

\paragraph{Q4. How is a DPC different from a Model Card, a Datasheet, or a Reward Report?}
It belongs to the same documentation lineage but has a different unit and purpose. Model Cards document a trained model's intended use; Datasheets document dataset motivation and provenance; Reward Reports track a deployed system's optimization target over time. A DPC is attached to a specific paper's RL or agentic \textit{claim}, is tiered by claim strength, and exists to bound what a result demonstrates about a decision process, rather than to document a static model, dataset, or deployed system.

\paragraph{Q5. Does every paper that uses RL-adjacent vocabulary need a full DPC?}
No. The card is tiered (Table~\ref{tab:dpc-tiers}). A completion-only DPO or RLHF paper can mark the model interface ``not applicable'' and restrict the adaptation surface to a persistent weight update, while still reporting data provenance, reference policy, and support limits. The extended fields (verifier coverage, cost frontiers, rollback protocols, etc.) only apply once a paper's claim reaches a tier that needs them.

\paragraph{Q6. What happens if a field is marked ``not applicable''?}
Nothing negative by itself, but the paper's claim is capped accordingly. Table~\ref{tab:dpc} states this directly: fields ``can be marked not applicable, but omissions constrain the claim.'' An n/a model interface field, for example, blocks a model-based control claim without affecting the paper's validity elsewhere.

\paragraph{Q7. Why separate action granularity from horizon/discount?}
Because conflating the two lets token-level optimization be misread as hierarchical or long-horizon control. Action granularity specifies \textit{what can be chosen} (token, response, tool call, plan, memory write, termination); the horizon or discount convention specifies \textit{how returns assign credit over time}. These are independent axes of a claim (Table~\ref{tab:dpc}).

\paragraph{Q8. Why does the DPC split ``prompt/task support'' from ``response/trajectory support''?}
Because broad prompt coverage can coexist with narrow response coverage: a method can span many domains while having only a handful of logged alternatives for any given prompt. Splitting the two (Section~\ref{sec:gaps}, ``Offline support diagnostics'') prevents one from silently standing in for the other.

\paragraph{Q9. How does the DPC handle LLM-as-judge evaluation?}
The reward/judge field should report the judge model family, prompt or rubric, calibration or disagreement checks, and whether the judge shares training data, lineage, or deployment incentives with the policy being trained, because shared blind spots and self-preference can bias the measured improvement (Section~\ref{sec:dpc}, citing prior work on LLM-as-judge reliability).

\paragraph{Q10. Is DPO ``real'' reinforcement learning?}
The DPC treats this as a claim question rather than a label dispute. DPO's loss is \textit{derived} from a KL-regularized preference RL objective, but its standard training loop is fixed-data supervised fitting on logged comparisons, not online policy improvement. Table~\ref{tab:dpo-full-dpc} (Appendix) gives the full field-by-field card: DPO supports a fixed-data preference alignment claim under stated support and data assumptions, not exploration, online control, or safe adaptation. See also the worked claim ceiling in Table~\ref{tab:audit}.

\paragraph{Q11. Does GRPO/RLVR training amount to ``improved reasoning''?}
The DPC narrows this claim: GRPO improved verifier reward performance on covered prompts under the reported base policy support, verifier behavior, sampling rule, and length/entropy dynamics (Section~\ref{sec:audit}; the full card is Table~\ref{tab:grpo-card}). It does not, by itself, establish broad reasoning capacity, robustness under verifier shift, or agentic competence; those require additional fields.

\paragraph{Q12. Are Reflexion, ReAct, and Voyager ``RL agents''?}
Not automatically. The stage-level test (Section~\ref{sec:taxonomy}) requires a policy or controller, a reward/cost functional, a stated data-generating process, a policy-improving update, and an evaluation distribution: all five. Reflexion's memory feedback, for instance, is best reported as in-context adaptation or memory-based search rather than reward-driven policy improvement, since the base method involves no weight update driven by a reward signal (Table~\ref{tab:boundary} in the appendix; see also Table~\ref{tab:classes}).

\paragraph{Q13. Is the DPC meant to rank papers by how many fields they report?}
No. Section~\ref{sec:alternatives} states this explicitly: missing fields ``do not lower a paper's quality score but limit which stronger interpretations reviewers should accept.'' The intended use is claim tiering, not a completeness scoreboard.

\paragraph{Q14. What should reviewers actually do with a DPC?}
Match the claim to its tier rather than demanding uniform rigor everywhere. Figure~\ref{fig:reviewer-rubric} gives a five-question rubric: What policy or controller changed? What generated the update data? Which reward, verifier, judge, or cost signal is trusted, and why? What support keeps the update inside a plausible data regime? What stronger claim is implied, and which missing field blocks it? A DPO paper should not be asked for online-RL evidence; an RLVR paper should not be asked for a world model but should be asked for verifier coverage and base policy support.

\paragraph{Q15. Can proprietary or safety-sensitive work still comply?}
The paper proposes feasible substitutes rather than full disclosure: behavior-policy summaries, reward/verifier cards, support maps, aggregate trace schemas, constraint frontiers, calibration reports, and resource budgets (Section~\ref{sec:recommendations}). Aggregate structure is preferable to no reporting when raw trajectories or deployment details cannot be released.

\paragraph{Q16. Where should a DPC appear in a submission?}
In the main paper or an appendix, not only in code (Section~\ref{sec:recommendations}); Appendix~\ref{app:template} provides a blank template. A minimal response-alignment card can be short; an agent or deployment card should include the fuller trace, cost, and safety fields from Table~\ref{tab:dpc-tiers}.

\paragraph{Q17. Does the DPC apply outside language models, e.g., to classical RL papers?}
The framework is scoped to LLM post-training and agent claims, since that is where ``RL'' is currently used most inconsistently across very different decision processes. Its fields are motivated by longstanding distinctions from classical RL: POMDPs, offline RL, CMDPs, model-based RL, options, meta-RL (Appendix~\ref{app:core-evolution}, Table~\ref{tab:core-lessons}); so the underlying lessons generalize even though the tiers are written for LLM claim types.

\paragraph{Q18. Does the DPC take a position on which RL algorithm is ``best''?}
No. Section~\ref{sec:dpc} describes the card as ``a reporting and review standard that accommodates different optimizers.'' A DPO-family paper can be judged as strong preference-alignment work without being held to an online-RL standard it never claimed.

\paragraph{Q19. What is the contextual bandit reduction, and why does it matter for the DPC?}
Section~\ref{sec:formal} shows that whole-response RLHF collapses to a contextual bandit under five conditions: independent prompts, whole-response actions, terminal reward fixed within the episode, between-episode updates only, and no tool calls, memory writes, or irreversible side effects during generation. This explains why early RLHF and many RLVR setups are tractable, and clarifies that violating any one condition (tool use, persistent memory, interactive users, causal process rewards, online drift) breaks the reduction and requires the fuller POMDP/CMDP fields (Appendices~\ref{app:bandit} and~\ref{app:agent-interface}) rather than response-level notation.

\paragraph{Q20. Does the DPC assume all safety constraints are the same kind of object?}
No. CMDPs give expected cumulative cost constraints, which are the right language for many current Safe RLHF methods, but the DPC (Section~\ref{sec:gaps}, ``State-conditional constraints''; Appendix~\ref{app:mathchecks}) also asks papers to specify whether a stronger semantics applies: tail risk, chance constraints, path-wise prohibitions, state-conditional monitors, or hard shields; since irreversible or user-specific harms are not always captured by an expected cost bound.

\paragraph{Q21. How was the literature synthesis behind the DPC conducted?}
It is explicitly a structured claim audit, not an exhaustive benchmark or paper census (Table~\ref{tab:reading-audit-protocol}, Appendix~\ref{app:evidence}). The protocol coded representative method families and boundary cases against fixed fields: stage optimized, state/belief, action granularity, reward/cost, support, value/uncertainty, model interface, adaptation surface; and checked nearby work before retaining any gap claim, to avoid over-broad statements such as ``LLM RL has no values'' (Appendix~\ref{app:duplicate}).

\paragraph{Q22. Isn't this paper more of a position piece than a paper with new theoretical or empirical results?}
Yes, by design. The contribution is a structured claim audit rather than a theorem or a new benchmark score: a literature reading pass (Appendix~\ref{app:evidence}) coded against fixed fields (Table~\ref{tab:reading-audit-protocol}), a qualitative maturity map (Table~\ref{tab:maturity}), and worked DPC instantiations for real methods (Table~\ref{tab:audit}, and Tables~\ref{tab:boundary} and~\ref{tab:dpo-full-dpc}, Appendix). Section~\ref{sec:alternatives} is explicit that this is ``a qualitative claim audit and worked examples, not a reviewer trial showing that DPCs improve decisions.'' The paper's stated next step is exactly to close that gap: a reporting audit, a reviewer study, and a submission pilot that would test the card's utility empirically.

\paragraph{Q23. What should a reviewer or area chair do if a paper's DPC doesn't match what the paper actually delivers?}
The paper does not prescribe review outcomes, but the answer follows from its claim-ceiling logic (Figure~\ref{fig:reviewer-rubric}). If a paper's DPC claims more than its evidence supports, say, it lists deployed adaptation fields without the update surface or rollback evidence to back them, the right move is to cap the paper's stated claims to the tier the evidence actually supports, not to penalize the submission outright; the fix is a revision to the claims, not to the method. If a paper's evidence is stronger than its DPC lets on, the ask is simply to update the card, since its job is accurate claim bounding rather than a scorecard authors are rewarded for filling out. Making this concrete with real review outcomes is left as future work.

\paragraph{Q24. What does a fully filled out DPC look like for an actual paper, not just the abstract template?}
Two worked tables are already in the paper. Table~\ref{tab:audit} gives claim ceilings for DPO, GRPO for math, and Agent Lightning, and Table~\ref{tab:dpo-full-dpc} (appendix) walks through a complete field-by-field DPC for DPO: each of the ten fields in Table~\ref{tab:dpc}, plus the strongest claim ceiling, each paired with the claim it does or doesn't support. Table~\ref{tab:grpo-card} gives the equivalent card for a GRPO/RLVR claim in the main text. The same template extends naturally to other well-known systems, e.g. PPO-RLHF/InstructGPT or DeepSeek-R1.

\paragraph{Q25. With a fixed list of fields, doesn't the DPC risk being either too rigid or, if fields are just free text, too vague to enforce?}
The design tries to sit between those two failure modes: the \textit{field names} are fixed (state/belief, action granularity, reward/cost, support, value/uncertainty, model interface, adaptation surface, Table~\ref{tab:dpc}), and \textit{which fields are required at which claim tier} is fixed (Table~\ref{tab:dpc-tiers}), but the \textit{content} of each field is open text rather than a controlled vocabulary, and any field can be marked not applicable. That gives reviewers a consistent checklist of questions to ask without forcing every paper into one RL ontology. The ``checklist theater'' risk is handled the same way: Section~\ref{sec:alternatives} treats the card as claim tiering, not a scored checklist, so authors aren't rewarded for padding fields that don't bear on their claim.

\paragraph{Q26. Doesn't this mean some well-known ``agentic'' systems shouldn't really be called RL at all?}
Often, yes, and the paper agrees rather than resists this. ReAct, Tree-of-Thoughts, Reflexion, Voyager, Decision Transformer, and Algorithm Distillation can all improve behavior without being reward-driven policy improvement stages. Rather than forcing these into an RL/non-RL binary, the DPC's adaptation surface and model interface fields, together with the explicit non-RL and boundary case categories in Table~\ref{tab:classes} and Table~\ref{tab:boundary} (appendix) and the non-RL adaptation tier of Table~\ref{tab:dpc-tiers}, are meant to make that distinction reportable on its own terms.

\paragraph{Q27. Who is supposed to fill out the DPC, and how does it actually help during review?}
Authors fill it out, at submission time, not reviewers or program committees after the fact. Section~\ref{sec:recommendations} is explicit: authors should include a DPC whenever a paper claims RL, agentic improvement, or adaptation, placed in the main paper or an appendix rather than buried only in code. A minimal response-alignment card can be short (Table~\ref{tab:dpc-tiers} gives the per-claim-tier minimum fields); an agent or deployment card needs the fuller trace, cost, and safety fields.

For review, the DPC changes what a reviewer is checking for. Instead of arguing from the paper's framing (``this is RL, so where is the exploration/control/safety evidence?''), the reviewer matches the stated claim tier against the fields the authors actually reported, using the five-question rubric in Figure~\ref{fig:reviewer-rubric}: What policy or controller changed? What generated the update data? Which reward, verifier, judge, or cost signal is trusted, and why? What support keeps the update inside a plausible data regime? What stronger claim is implied, and which missing field blocks it? This does three concrete things for review quality. First, it prevents claim inflation: a paper cannot casually use RL/agentic language for stronger conclusions than the reported fields support (Table~\ref{tab:dpc}, ``omissions constrain the claim''). Second, it prevents claim deflation: reviewers are told not to demand online-RL or world-model evidence from a paper that only claims fixed-data preference alignment (Q14). Third, it makes disagreements auditable: if a reviewer and author disagree about what a result shows, the dispute reduces to which DPC field is missing or contested, rather than a debate over what ``RL'' should mean (Q13, Q23). The card is explicitly not a completeness scoreboard (Section~\ref{sec:alternatives}); it is a shared checklist that lets authors state a claim precisely and lets reviewers check that claim against evidence rather than against vocabulary.

\end{document}